\pdfoutput=1
\documentclass[letterpaper]{article} 
\usepackage[preprint]{aaai2027}
\usepackage[hyphens]{url}  
\usepackage{graphicx} 
\usepackage{natbib}  
\usepackage{caption} 
\usepackage{booktabs}
\usepackage{amsfonts}
\usepackage{amsmath}
\usepackage{amssymb}
\usepackage{multirow}
\usepackage{subcaption}

\copyrighttext{Accepted to AAAI 2027.}

\def\isArxiv{1}

\title{Rethinking Calibration for Vision--Language Model Weight Pruning: Source Selection, Stream Design, and Module-Specific Sensitivity}

\author{
    Hanyun Cui\textsuperscript{\rm 1}\equalcontrib,
    Fansen Meng\textsuperscript{\rm 2}\equalcontrib,
    Yuan Meng\textsuperscript{\rm 1}\corresponding,
    Yufeng Yao\textsuperscript{\rm 2},
    Kangye Ji\textsuperscript{\rm 1},
    Zhi Wang\textsuperscript{\rm 1}\corresponding
}
\affiliations{
    \textsuperscript{\rm 1}Shenzhen International Graduate School, Tsinghua University\\
    \textsuperscript{\rm 2}South China University of Technology\\
    cuihj26@mails.tsinghua.edu.cn, wangzhi@sz.tsinghua.edu.cn
}

\begin{document}

\maketitle
\thispagestyle{empty}

\begin{abstract}
Weight pruning provides an effective means of deploying vision--language models (VLMs) under resource constraints. However, existing methods typically rely on a fixed calibration dataset and a shared multimodal forward stream across heterogeneous modules, leaving the optimization potential of calibration data largely unexplored. In this work, we present the first systematic study of this overlooked design space and explore two fundamental questions: \textit{what} calibration data should be used, and \textit{how} should it be used across heterogeneous VLM modules? Specifically, across five VLM backbones spanning frozen and multimodally adapted language models, representative pruning families, and four evaluation benchmarks, we establish three key findings.
First, task matching is an unreliable calibration-source heuristic. Input-representation proximity to the evaluation data does not predict post-pruning activation fidelity.
Second, joint and factorized calibration are not interchangeable. A shared multimodal stream favors visual-token fidelity at the expense of textual representations, and the preferred stream is governed by whether the language model underwent multimodal adaptation during training.
Third, factorization exposes asymmetric source requirements across modules that source diversity alone cannot explain. The vision encoder remains broadly robust across natural-image sources and visual domain shifts, whereas the language model degrades with generic web text and benefits from text that preserves visually grounded linguistic structure.
Overall, our study reframes calibration from a fixed procedural step into a practical optimization dimension for VLM pruning, revealing cross-modal heterogeneity as a key to unlocking the performance potential of model compression.

\end{abstract}

\begin{links}
    \link{Code}{https://github.com/ZzzzzzHhhhhhh/Rethinking-VLM-Calibration}
\end{links}

\section{Introduction}

\begin{figure}[t]
\centering
\includegraphics[width=0.98\columnwidth]{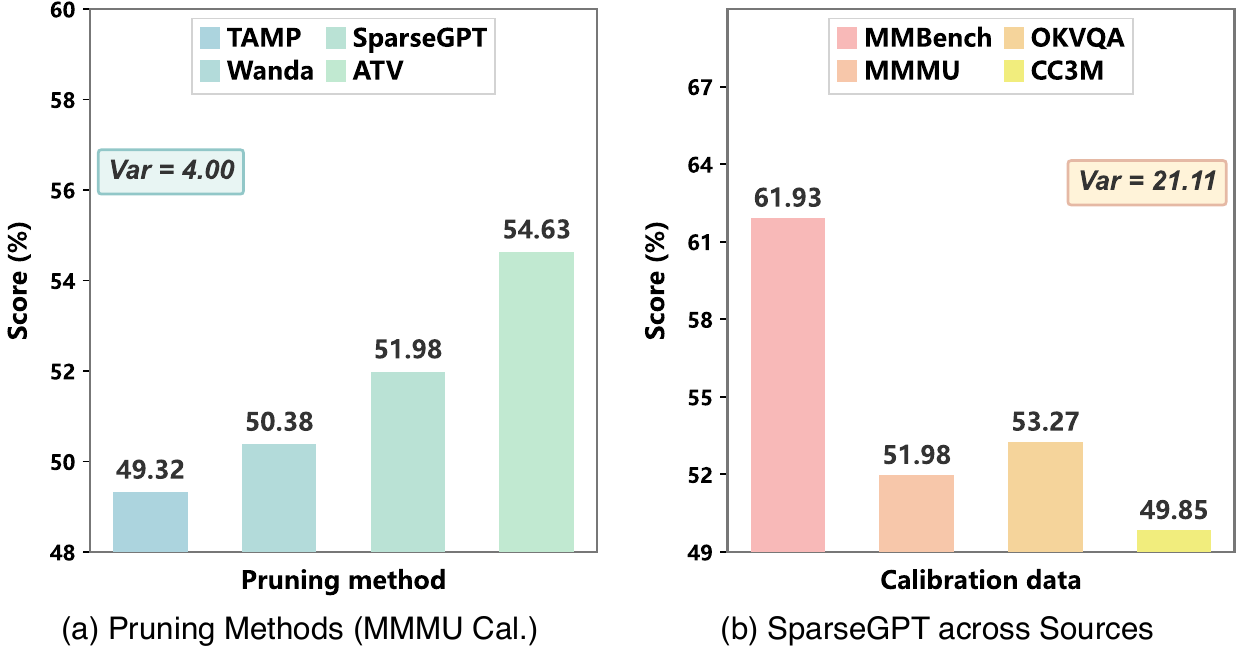}
\caption{Calibration data can matter as much as the pruning method. Using BLIP-2 FlanT5-XL on MMBench, we compare (a) different pruning methods calibrated on MMMU and (b) SparseGPT calibrated on different datasets. The substantial variation induced by calibration data motivates treating calibration as an independent design dimension in VLM weight pruning.}
\label{fig:calibration-importance}
\end{figure}

Deploying vision--language models (VLMs) under resource constraints is challenging due to their substantial memory and computational demands \citep{sung2024ecoflap,liang2025efficientllava}. Post-training weight pruning offers a practical solution without costly retraining \citep{frantar2023sparsegpt,sun2024wanda,dong2024prunerzero,yin2024owl}. Because weight-importance estimation relies partly on calibration statistics, calibration directly shapes pruning decisions \citep{williams2024impact,ji2025beware}. As shown in Figure~\ref{fig:calibration-importance}, changing the calibration data can affect performance as much as, or even more than, changing the pruning method. Yet existing methods typically adopt a fixed recipe, using one paired dataset and a single end-to-end forward stream across all modules \citep{sung2024ecoflap,wu2025ukmp,li2026atv}. This convention is particularly restrictive for VLMs, whose vision encoder, multimodal connector, and language model process heterogeneous inputs \citep{liu2023llava,li2023blip2}. Despite this heterogeneity, calibration has not been systematically examined as an independent design dimension in VLM weight pruning. We provide the first study that jointly investigates calibration-source selection and module-wise stream assignment. Specifically, we ask two coupled questions: \emph{which sources should be used for calibration}, and \emph{how should those sources be assigned across heterogeneous modules}?

Neither decision has been systematically investigated in VLM weight pruning. Since calibration itself has rarely been isolated as an independent factor in VLM pruning, the closest evidence comes from LLM pruning. For LLM weight pruning, task-specific data helps in some settings but offers no consistent advantage over general-domain sources in others \citep{khanal2024evaluating,bandari2024c4,williams2024impact}. These mixed findings leave unclear what makes a calibration source effective. For VLM weight pruning, existing methods recognize modality heterogeneity through component selection, sparsity allocation, or modality-aware importance estimation \citep{sung2024ecoflap,liang2025efficientllava,wu2025ukmp,lee2025tamp,li2026atv}. Nevertheless, representative pipelines typically feed paired image--text samples through the complete model and derive pruning statistics for the vision encoder and language model from the same end-to-end forward pass \citep{sung2024ecoflap,wu2025ukmp}. Thus, source selection has been studied largely outside VLMs, while module-aware VLM weight pruning has left the calibration input stream fixed.

To address the first question, we examine the most intuitive heuristic: calibration data should match the target task. Our results challenge the validity of this heuristic. In VLM weight pruning, task identity is an unreliable predictor of calibration quality, and task-matched calibration data often yield worse pruning performance than alternative data sources, even on their corresponding target benchmark. The appeal of task matching comes from a natural semantic premise that examples closer in meaning to the evaluation data should provide more relevant evidence for preserving task performance. We test this premise directly by examining whether calibration--evaluation semantic similarity predicts post-pruning decoder activation drift on the target benchmark. Our results reveal little correspondence between the two. A calibration source can be the closest semantic neighbor of a benchmark without inducing more benchmark-like activations than seemingly unrelated sources. This mismatch explains why task matching is unreliable, because calibration does not supervise the target task and instead samples the activation statistics from which pruning infers weight importance.

We then address the second question: should the same calibration stream serve both pruned modules? We compare two strategies. The first passes paired image--text samples through the complete VLM and collects statistics for the vision encoder and language model from the same forward pass, which we call \emph{joint calibration}. The second calibrates and prunes the two modules independently with their modality-specific inputs, which we call \emph{factorized calibration}. We compare the two strategies on BLIP-2 FlanT5-XL and Qwen2-VL-7B and observe clear but opposing performance trends across the two architectures, indicating that neither calibration structure is universally preferable. Our analysis further reveals an asymmetric representational effect in which joint calibration better preserves visual-token activations at the expense of deviations in text-token activations from the dense model. Across five VLM backbones and a controlled weight-restoration test, we trace this reversal to multimodal language-model adaptation, yielding a practical pre-pruning rule that favors factorized calibration for frozen language models and joint calibration for adapted ones.

Although neither calibration structure is uniformly preferable across architectures, factorization provides a controlled setting for isolating module-specific source requirements. We therefore ask: once the two modules are calibrated separately, do they benefit from different source-selection rules? Within the factorized BLIP-2 setting, we observe a clear asymmetry. Vision-side performance varies only modestly across the considered natural-image sources, whereas language-side performance is substantially more sensitive to the textual source. In particular, generic web text such as C4 performs worse than text derived from multimodal datasets. Multimodal-derived text verbalizes visual entities, attributes, actions, and relations, or organizes language around image-dependent queries and candidate interpretations. These properties may better exercise language-side computations relevant to multimodal inference.

Taken together, these findings highlight calibration as a consequential yet underexplored design dimension in VLM weight pruning. The interactions among calibration source, module assignment, multimodal training history, and modality open promising directions for developing more effective pruning strategies for multimodal models.

Our contributions are summarized as follows.
\begin{itemize}
\item We provide the first systematic study of calibration in VLM weight pruning, investigating how calibration sources should be selected and assigned across heterogeneous modules.
\item We show that task matching is an unreliable criterion for calibration-source selection and reveal that semantic proximity does not necessarily translate into pruning-relevant activation statistics.
\item We demonstrate opposing performance trends between joint and factorized calibration across five VLM backbones, trace the reversal through activation-drift and weight-restoration analyses to multimodal adaptation of the language model, establish a practical pre-pruning stream-selection guideline, and uncover asymmetric module-specific source sensitivities across vision and language modules.
\end{itemize}

\section{Related Work}

\subsection{Weight Pruning Methods for Vision--Language Models}

Post-training weight pruning reduces model size and computation by estimating parameter importance from data-dependent statistics\ifdefined\isArxiv, complementing broader sparsity, caching, and storage-efficient adaptation methods for foundation and embodied models \citep{wang2026samcl,ji2026bac,ji2026sag,ji2026testtime}\fi. In large language models (LLMs), methods such as SparseGPT, Wanda, LLM-Pruner, SliceGPT, and ShortGPT have demonstrated the effectiveness of one-shot and structural pruning \citep{frantar2023sparsegpt,sun2024wanda,ma2023llmpruner,ashkboos2024slicegpt,men2025shortgpt}. Vision--language models (VLMs) introduce additional challenges through their heterogeneous vision encoders, multimodal connectors, and language models \citep{liu2023llava,li2023blip2}. Existing VLM pruning methods focus primarily on pruning criteria and sparsity allocation: ECoFLaP uses coarse-to-fine layer-wise global importance, EfficientLLaVA searches automated pruning policies, UKMP applies modality-aware structured pruning with progressive recovery, TAMP adapts layer-wise pruning to multimodal tokens, and ATV-Pruning applies asymmetric visual--textual pruning \citep{sung2024ecoflap,liang2025efficientllava,wu2025ukmp,lee2025tamp,li2026atv}. Even when analyzing modality-dependent token sensitivity, both TAMP and ATV-Pruning collect statistics from a single shared multimodal forward pass in which text representations remain conditioned on visual tokens. In contrast, we vary the calibration stream entering the language model under fixed pruning criteria and show that the preferred stream reverses across backbones even for TAMP and ATV-Pruning.

\subsection{Calibration Data for Weight Pruning}

Calibration data provides the activation statistics used by weight pruning methods. In LLM pruning, Williams and Aletras show that calibration-source choice substantially affects both pruning and quantization, while Bandari et al. show that standard corpora such as C4 are not universally optimal and that task-matched calibration does not consistently help \citep{williams2024impact,bandari2024c4}. Follow-up work further examines calibration sensitivity and self-generated calibration data \citep{ji2025beware,williams2025selfcalibration}\ifdefined\isArxiv, echoing findings in sample selection and visuomotor policy curation that surface data-selection criteria can introduce bias or degrade downstream fidelity \citep{ji2026jumpteaching,cui2026illusion}\fi. Because these studies target unimodal LLMs, calibration for VLM pruning remains underexplored: existing VLM methods such as TAMP and ATV-Pruning tie calibration to specific pruning pipelines rather than isolating calibration input structure \citep{lee2025tamp,li2026atv}. How calibration source, stream coupling, and multimodal training history interact across heterogeneous VLM modules therefore remains largely uncharacterized.

\begin{figure}[t]
\centering
\includegraphics[width=0.98\columnwidth]{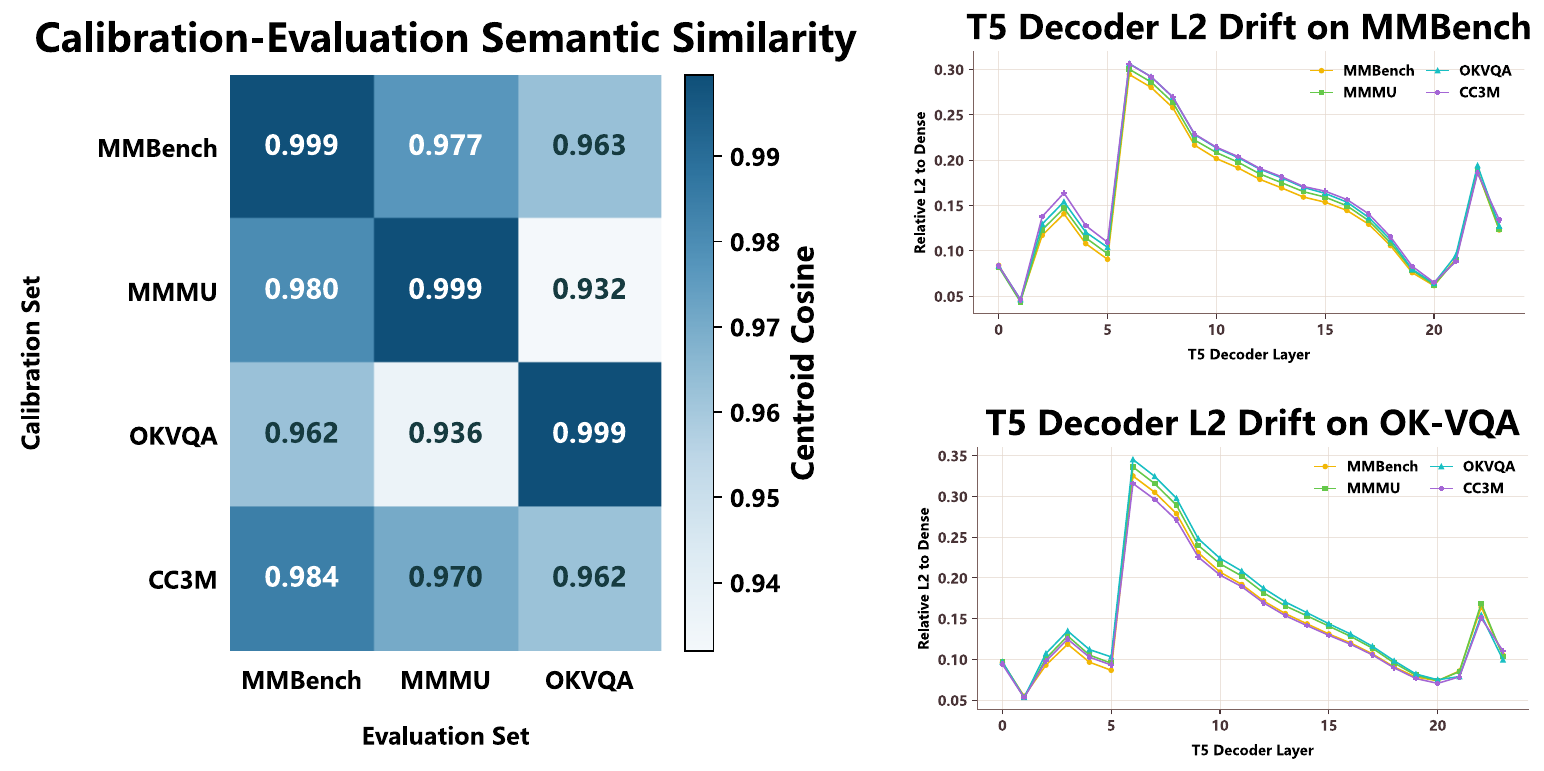}
\caption{Semantic similarity does not predict decoder activation drift. Left shows centroid-cosine similarity between calibration and evaluation sets. Right shows per-layer relative $\ell_2$ drift of T5 decoder activations on MMBench (top) and OK-VQA (bottom). Despite different semantic similarities, calibration sets produce nearly identical drift profiles.}
\label{fig:calib-semantic-drift}
\end{figure}

\section{Preliminaries}

\subsection{Weight Pruning for VLMs}

The VLM considered here is represented as $M=(V,C,L)$, where $V$, $C$, and $L$ denote the vision encoder, vision--language connector, and language model, respectively. The pruning target is either both $V$ and $L$ or $L$ alone, while $C$ remains unpruned \citep{sung2024ecoflap,lee2025tamp}. Let $S_V$ and $S_L$ denote the collections of layer-wise calibration statistics for $V$ and $L$, respectively.

Given a multimodal calibration set $\mathcal{D}_{\mathrm{mm}}$, the forward process through $M$ supplies $L$ with textual tokens and visual representations produced by $V$ and mapped by $C$. When both $V$ and $L$ are pruned, their statistics are obtained from the same multimodal forward process as
\begin{equation}
(S_V,S_L)=\Psi_{V,L}(M,\mathcal{D}_{\mathrm{mm}}),
\end{equation}
where $\Psi_{V,L}$ denotes the corresponding statistic-collection procedure. For $L$-only pruning, the collected statistics are written as $S_L=\Psi_L(M,\mathcal{D}_{\mathrm{mm}})$.

\subsection{Calibration Data for Weight Pruning}

Let $\mathcal{D}_{\mathrm{cal}}=\{x_i\}_{i=1}^{N}$ be a calibration set of $N$ samples randomly drawn from a pretraining corpus or a task-specific dataset. For layer $l$, $\mathcal{W}_l$ denotes its weights, and $T_l(\mathcal{D}_{\mathrm{cal}})$ denotes calibration statistics derived from forward passes \citep{sun2024wanda}. Many data-dependent weight-pruning criteria can be abstracted as
\begin{equation}
s_l(w)=\Phi_l\!\left(
w,T_l(\mathcal{D}_{\mathrm{cal}})
\right),
\qquad w\in\mathcal{W}_l,
\end{equation}
where $\Phi_l$ denotes the importance-scoring function associated with the pruning criterion.

\section{Rethinking Calibration for Vision--Language Model Weight Pruning}

\subsection{Calibration Source}
\emph{Does a task-matched source provide the most useful pruning evidence?}

An intuitive assumption when selecting calibration data is to match the target task to preserve benchmark performance after pruning. In language models, calibrating on data from the target task does not reliably yield the best performance on that task \citep{bandari2024c4}. This evidence is confined to unimodal models, and whether task matching benefits VLM weight pruning remains untested.

\paragraph{Semantic Proximity.}

\begin{figure}[t]
\centering
\includegraphics[width=0.98\columnwidth]{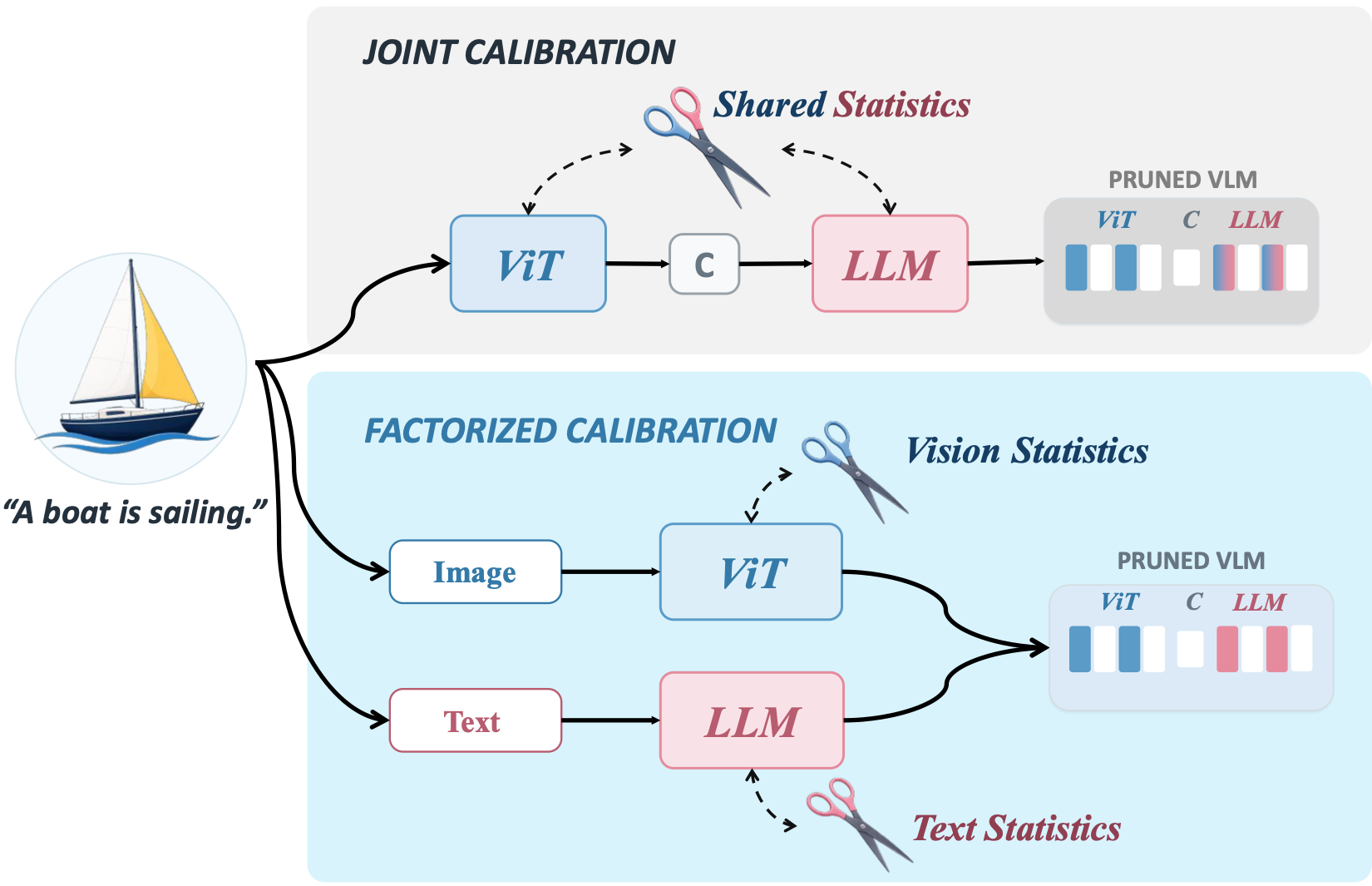}
\caption{Joint and factorized calibration for VLM weight pruning. Joint calibration collects pruning statistics for the vision encoder and language model from a shared multimodal forward pass, whereas factorized calibration collects them independently using modality-specific inputs.}
\label{fig:example}
\end{figure}

Task matching rests on a semantic premise: a source drawn from the target distribution shares its inputs, attains the highest semantic proximity under $\mathrm{sim}_{\mathrm{sem}}$, and should therefore provide the most informative statistics for preserving target weights. We make this premise measurable by quantifying proximity between a candidate calibration source $\mathcal{D}_k$ (a specific choice of $\mathcal{D}_{\mathrm{mm}}$) and a target $\mathcal{B}_j$ in the input-embedding space of the language model. For each sample we take the LLM-input embedding $g(\cdot)$, namely the visual tokens produced by $V$ and mapped by $C$ together with the text-token embeddings, and pool it into a single vector. Writing $\bar{g}(\cdot)$ for the mean embedding of a set, we define
\begin{equation}
\mathrm{sim}_{\mathrm{sem}}(\mathcal{D}_k, \mathcal{B}_j)
= \cos\!\left(\bar{g}(\mathcal{D}_k),\, \bar{g}(\mathcal{B}_j)\right).
\end{equation}
Because $\mathrm{sim}_{\mathrm{sem}}$ operates on the representation the model actually consumes, a task-matched pair attains high proximity, predicting that closer sources should better preserve target activations.

Figure~\ref{fig:calib-semantic-drift} refutes this prediction. Semantic proximity to a target ranges from $0.999$ for its own data to $0.932$, yet the decoder drift these sources induce is nearly identical across all layers on both OK-VQA and MMBench. Even data from the target itself yields no more target-like activations than the most distant source, decoupling semantic proximity from pruning-relevant activations so that task matching fails at its first step.

\paragraph{Beyond Centroid Proximity.}
To verify that this decoupling is not an artifact of mean-embedding aggregation in centroid cosine similarity, we evaluate sample-level 5-nearest-neighbor similarity (kNN-5) and distribution-level squared Maximum Mean Discrepancy ($\mathrm{MMD}^2$) in the language-model input space. Across two backbones (Qwen2-VL-7B and Qwen3-VL-8B), three target benchmarks, two pruning methods (ATV and TAMP), and both visual and textual token modalities (24 settings total, 12 per modality), evaluating four candidate calibration sources per setting, the closest source yields the lowest post-pruning activation drift in only 10 of 24 settings under kNN-5 (5 of 12 per modality) and 14 of 24 under $\mathrm{MMD}^2$ (7 of 12 per modality). Input proximity therefore fails to guarantee lower activation drift beyond mean pooling.

\subsection{Calibration Stream}
\emph{Should heterogeneous modules share the same calibration stream?}

A VLM couples a vision encoder $V$, a connector $C$, and a language model $L$ that process fundamentally different token types. Conventional VLM pruning nonetheless collects statistics for $V$ and $L$ from one shared forward pass. We ask whether this shared stream is equally appropriate for both modules, contrasting it with modality-specific calibration for each module (Figure~\ref{fig:example}).

\paragraph{Joint Calibration.}
Joint calibration is the conventional stream, where a single paired image--text source $\mathcal{D}_{\mathrm{mm}}=\{(v_i,t_i)\}$ passes through the complete model. The vision encoder and connector map each image to visual tokens $C(V(v_i))$, which are prepended to the text-token embeddings and processed together by $L$. Both modules are exercised in one forward pass, yielding
\begin{equation}
(S_V, S_L) = \Psi_{V,L}(M, \mathcal{D}_{\mathrm{mm}}),
\end{equation}
so $L$ is calibrated on a mixed visual--textual sequence whose visual-token count and placement follow the native multimodal input construction of the backbone.

\paragraph{Factorized Calibration.}
Factorized calibration decouples the two collections and drives each module with a source in its own modality. The vision encoder is calibrated from an image-only source $\mathcal{D}_{\mathrm{img}}$ and the language model from a text-only source $\mathcal{D}_{\mathrm{txt}}$, collecting each statistic through its own module rather than through $M$ as
\begin{equation}
S_V = \Psi_{V}(V, \mathcal{D}_{\mathrm{img}}),
\qquad
S_L = \Psi_{L}(L, \mathcal{D}_{\mathrm{txt}}).
\end{equation}
The essential difference from joint calibration is not the use of two datasets, but what $L$ receives. In all controlled stream comparisons, both streams use the exact same underlying image--text examples, and factorized calibration removes only the visual tokens $C(V(\cdot))$ from the forward pass of $L$ so that $S_L$ is derived purely from text. While $V$ is still pruned from images via $\Psi_V$, $L$ is pruned from statistics that either include or exclude visual tokens.

\paragraph{Effect on Pruning Statistics.}
Removing visual tokens directly alters the importance statistics that govern weight retention. For weight--activation pruners such as Wanda, each weight $W_{ij}$ is scored by $|W_{ij}|\cdot\|X_j\|_2$, where the squared input activation norm decomposes over visual tokens $X_V$ and text tokens $X_T$ as
\begin{equation}
\|X_j\|_2^2 = \|X_{V,j}\|_2^2 + \|X_{T,j}\|_2^2.
\end{equation}
Joint calibration retains the visual-token contribution $\|X_{V,j}\|_2^2$, whereas factorized calibration removes it. On Cosmos3-Edge, visual tokens account for 51.4\% of valid calibration tokens on MMBench, 86.7\% on MMMU, and 90.3\% on OK-VQA, yet per-layer sparsity moves by only about 0.01 across streams. The calibration stream therefore changes which specific weights are kept rather than simply reallocating layer-wise sparsity.

\paragraph{Activation Fidelity.}
Accuracy identifies the better calibration stream but does not reveal which internal representations are preserved. We therefore compare the joint- and factorized-calibrated models with their dense counterparts on the same held-out multimodal inputs.

For BLIP-2 FlanT5-XL, we record the outputs of all 24 T5 encoder blocks and partition encoder positions into visual tokens and non-padding text tokens. For Qwen2-VL-7B, we record all 28 language-model blocks and partition valid positions into visual and text tokens. For calibration stream $c\in\{\mathrm{joint},\mathrm{factorized}\}$, let $h_l^{(c)}(x,p)$ denote the hidden state at block $l$ and position $p$, and let $h_l^{(0)}(x,p)$ denote the dense reference. We measure relative $\ell_2$ drift as
\begin{equation}
r_l^{(c)}(x,p)
=
\frac{
\left\lVert
h_l^{(c)}(x,p)-h_l^{(0)}(x,p)
\right\rVert_2
}{
\max\!\left(
\left\lVert h_l^{(0)}(x,p)\right\rVert_2,
\epsilon
\right)
},
\label{eq:activation-fidelity}
\end{equation}
where $\epsilon=10^{-8}$, averaged over valid positions, evaluated inputs, and model blocks.

\begin{figure}[t]
\centering
\includegraphics[width=0.98\columnwidth]{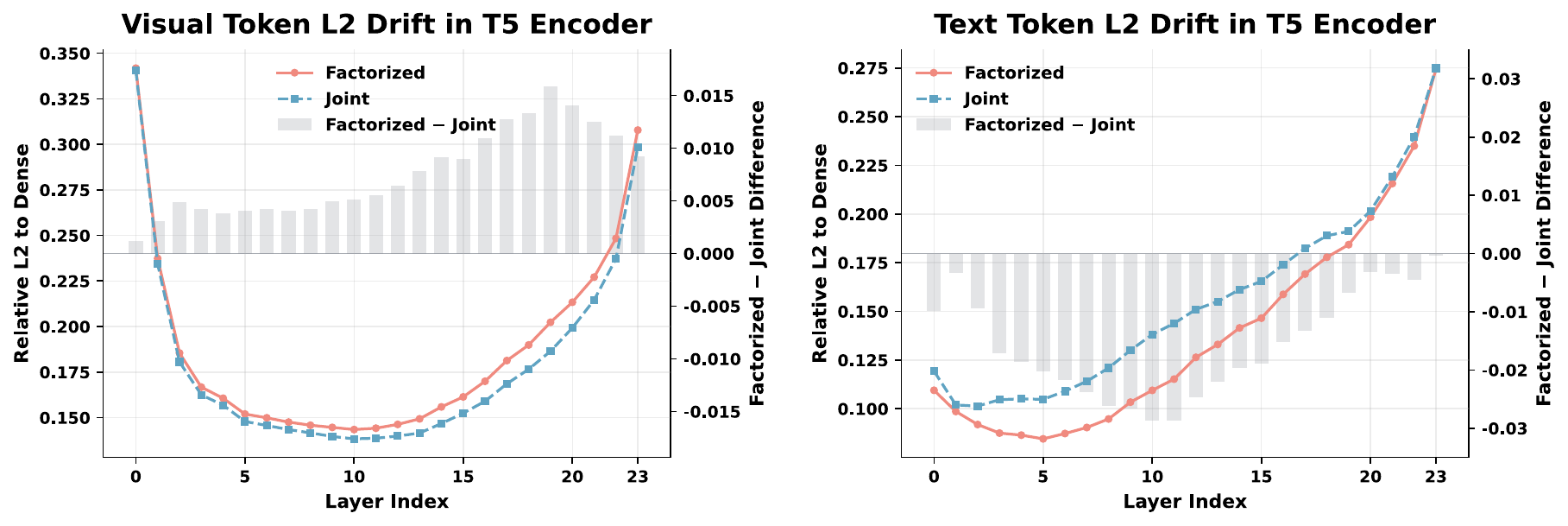}
\caption{Layer-wise activation drift in the T5 encoder. Curves show relative $\ell_2$ drift from the dense model for visual tokens (left) and text tokens (right). Gray bars show Factorized minus Joint, where positive values favor joint calibration and negative values favor factorized calibration. Lower values indicate higher fidelity.}
\label{fig:t5-layer-activation-drift}
\end{figure}

Figure~\ref{fig:t5-layer-activation-drift} exposes a modality-dependent trade-off on BLIP-2: joint calibration lowers visual-token drift in all 24 blocks (averaging $0.1788$ versus $0.1864$, a $4.1\%$ relative reduction), whereas factorized calibration lowers text-token drift in every block (averaging $0.1383$ versus $0.1540$, avoiding $11.4\%$ higher textual drift). This gap peaks in intermediate blocks and narrows near the final encoder output. Crucially, the textual gain from factorization ($0.0157$) is approximately $2.1$ times larger than its visual cost ($0.0076$), consistent with the 35 of 48 accuracy wins of factorized calibration on BLIP-2.

\begin{figure}[t]
\centering
\includegraphics[width=0.98\columnwidth]{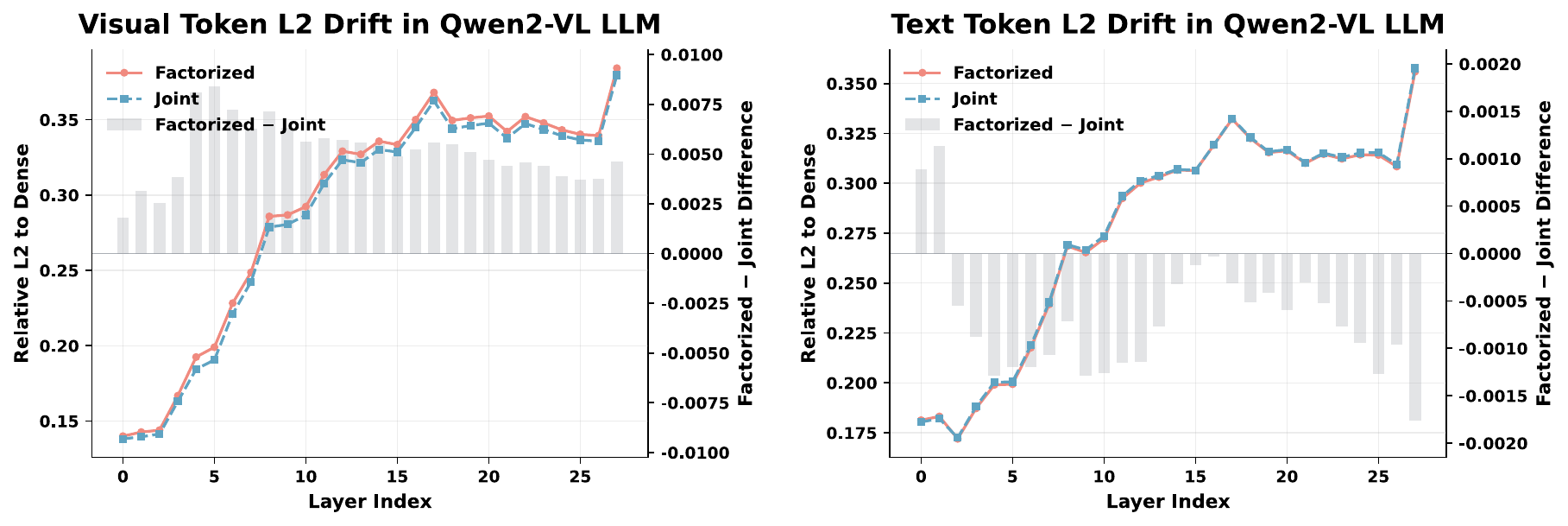}
\caption{Layer-wise activation drift in the Qwen2-VL-7B language model. Curves show relative $\ell_2$ drift from the dense model, measured over visual tokens (left) and text tokens (right). Gray bars show Factorized minus Joint, where positive values favor joint calibration and negative values favor factorized calibration. Lower values indicate higher fidelity.}
\label{fig:qwen2vl-layer-activation-drift}
\end{figure}

Figure~\ref{fig:qwen2vl-layer-activation-drift} reveals the same trade-off on Qwen2-VL-7B with the opposite balance: joint calibration better preserves visual-token representations throughout the language model, whereas factorized calibration lowers text-token drift beyond the early blocks, and the visual gain substantially outweighs the textual cost. Across all 18 evaluated Qwen2-VL settings, joint calibration reduces visual-token drift in every case, and among the 17 non-tied settings, the lower-drift stream achieves higher downstream accuracy in 13 cases.

Both architectures therefore share the same internal mechanism: joint calibration protects visual-token representations while factorized calibration protects text-token representations. Their opposite accuracy outcomes reflect which modality dominates this drift trade-off, namely text on BLIP-2 versus vision on Qwen2-VL-7B, a balance we trace across five backbones to whether the language model underwent multimodal adaptation during training.

\subsection{Module-Specific Calibration Sources}
\emph{Which calibration sources are most effective for each module after factorization?}

Factorization also allows the calibration sources for $V$ and $L$ to be varied independently. Within the factorized BLIP-2 setting, we vary the image source $\mathcal{D}_{\mathrm{img}}$ for $V$ and the text source $\mathcal{D}_{\mathrm{txt}}$ for $L$ independently to compare module-specific source sensitivity.

\paragraph{Image Source for the Vision Encoder.}
The vision encoder is largely insensitive to the choice of image source. Across CC3M and downstream multimodal benchmarks, changing $\mathcal{D}_{\mathrm{img}}$ produces only minor performance differences, with no source consistently dominating. Although these datasets differ in task and annotation, their images share similar low- and mid-level natural-image statistics, which dominate the patch activations used for importance estimation. A representative natural-image source is therefore generally sufficient for calibrating the vision encoder.

\begin{figure}[t]
\centering
\includegraphics[width=0.98\columnwidth]{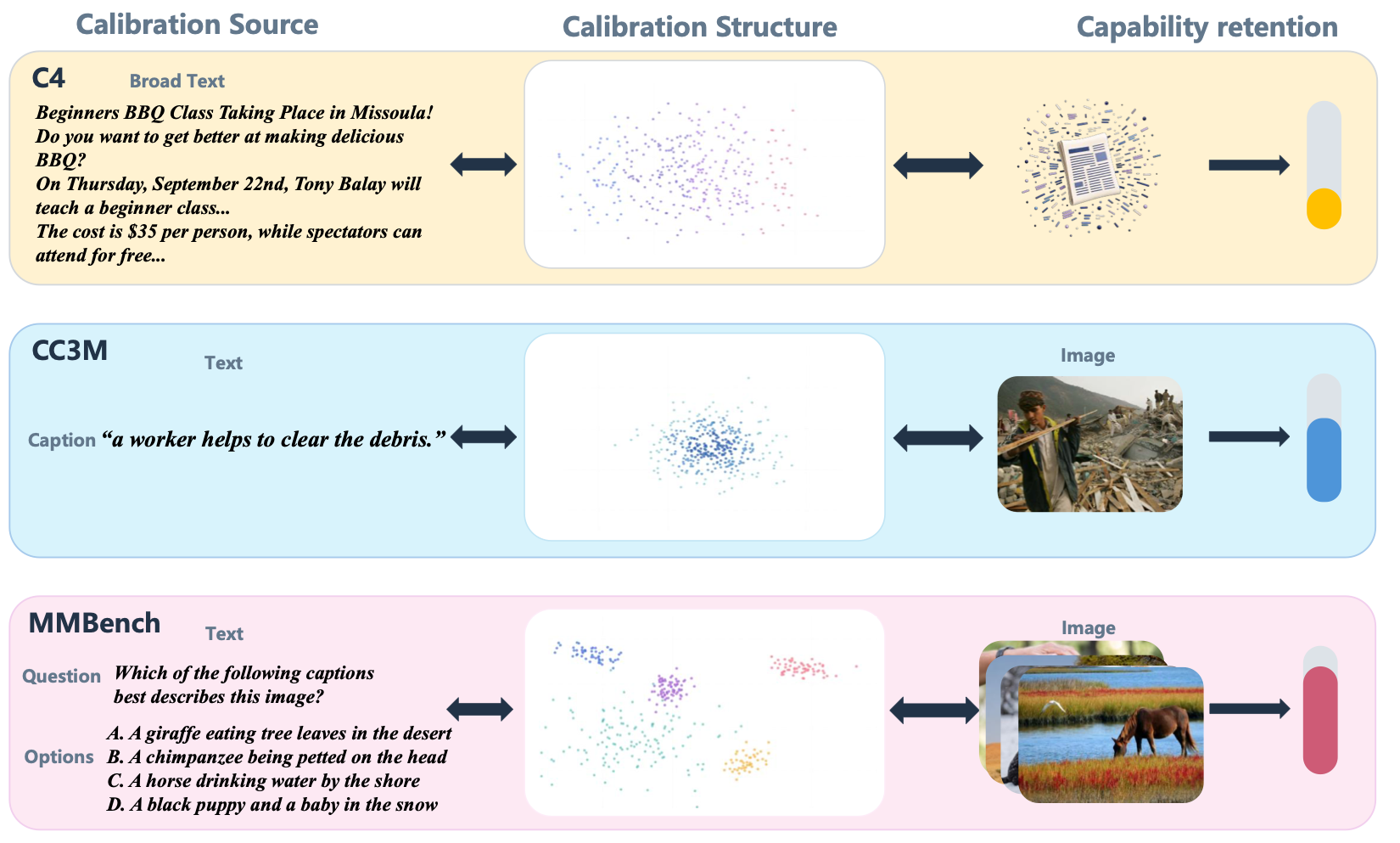}
\caption{Calibration-text structure affects capability retention under factorized calibration. Generic C4 passages provide broad language-only context, whereas multimodal-derived text acts as a textual proxy for visually conditioned inference. CC3M captions verbalize a single visual scene, while MMBench questions and options expose multiple candidate visual interpretations and their decision structure.}
\label{fig:text-calibration-structure}
\end{figure}

\paragraph{Text Source for the Language Model.}
The language model shows substantially greater source sensitivity. Task matching cannot explain this ordering, since text from a benchmark does not consistently provide its own best calibration. Instead, performance depends on which language-side computations are exercised after the visual prefix is removed. As illustrated in Figure~\ref{fig:text-calibration-structure}, multimodal-derived text retains the linguistic structure of visually conditioned inference without reintroducing visual-token activations. CC3M captions explicitly verbalize visible entities, attributes, actions, and relations, while visual-question-answering prompts organize language around image-dependent queries and decisions. Multiple-choice prompts further expose several candidate visual interpretations per sample, broadening the visually grounded concepts and relations exercised in $L$.

In contrast, C4 primarily exercises unconstrained language modeling with no systematic connection to visual evidence or image-conditioned decisions. Factorized calibration thus succeeds when it removes the visual-token-dominated stream while retaining multimodal relevance through the textual source.

\section{Experiments}

\begin{table*}[t]
\centering
\small
\setlength{\tabcolsep}{3.0pt}
\begin{tabular}{l ccc ccc ccc ccc}
\toprule
& \multicolumn{3}{c}{SparseGPT}
& \multicolumn{3}{c}{Wanda}
& \multicolumn{3}{c}{TAMP}
& \multicolumn{3}{c}{ATV} \\
\cmidrule(lr){2-4}
\cmidrule(lr){5-7}
\cmidrule(lr){8-10}
\cmidrule(lr){11-13}
Calibration
& MMB & MMMU & OKV
& MMB & MMMU & OKV
& MMB & MMMU & OKV
& MMB & MMMU & OKV \\
\midrule
Dense model
& 67.52 & 28.47 & 41.19
& 67.52 & 28.47 & 41.19
& 67.52 & 28.47 & 41.19
& 67.52 & 28.47 & 41.19 \\
\midrule
\multicolumn{13}{l}{\textit{Joint calibration}} \\
MMBench
& \textbf{61.93} & \textbf{27.05} & 37.06
& 52.53 & 25.29 & 33.33
& \textbf{51.00} & \textbf{25.95} & \textbf{38.97}
& 54.54 & 25.93 & 37.82 \\
MMMU
& 51.98 & 25.88 & 34.94
& 50.38 & 25.10 & 35.00
& 49.32 & 25.69 & 37.92
& 54.63 & 26.35 & 38.28 \\
OK-VQA
& 53.27 & 26.59 & \textbf{37.97}
& \textbf{52.97} & \textbf{25.57} & \textbf{35.37}
& 48.19 & 24.70 & 38.84
& \textbf{58.24} & \textbf{26.62} & 37.48 \\
CC3M
& 49.85 & 25.99 & 35.49
& 50.13 & 24.60 & 34.77
& 49.83 & 25.38 & 38.56
& 53.80 & 26.04 & \textbf{39.19} \\
\midrule
\multicolumn{13}{l}{\textit{Factorized calibration}} \\
MMBench
& \textbf{64.70} & 27.97 & 35.89
& \textbf{54.65} & 25.94 & 35.08
& \textbf{58.77} & 26.21 & 37.19
& \textbf{58.44} & \textbf{27.31} & 36.90 \\
MMMU
& 60.08 & 27.59 & 35.56
& 54.23 & \textbf{26.69} & 34.37
& 57.20 & 26.58 & 36.56
& 57.17 & 26.89 & 36.01 \\
OK-VQA
& 60.36 & 28.03 & \textbf{37.11}
& 52.46 & 26.21 & \textbf{36.52}
& 54.19 & 25.89 & \textbf{38.44}
& 51.72 & 25.71 & \textbf{37.82} \\
CC3M
& 62.30 & \textbf{28.04} & 36.34
& 54.33 & 26.27 & 35.96
& 58.40 & \textbf{27.08} & 37.81
& 56.16 & 26.49 & 36.95 \\
\bottomrule
\end{tabular}
\caption{Joint and factorized calibration on BLIP-2 FlanT5-XL at 50\% sparsity with 128 samples. Accuracy (\%) is reported on MMBench (MMB), MMMU, and OK-VQA (OKV) across four calibration sources and four pruning methods. Bold marks the best calibration source for each benchmark within each pruning method and calibration stream.}
\label{tab:calibration-matrix-joint-factorized}
\end{table*}

\begin{table*}[t]
\centering
\small
\setlength{\tabcolsep}{1.5pt}
\begin{tabular}{l ccc ccc ccc ccc ccc}
\toprule
& \multicolumn{3}{c}{C4 text}
& \multicolumn{3}{c}{CC3M text}
& \multicolumn{3}{c}{OK-VQA text}
& \multicolumn{3}{c}{MMBench text}
& \multicolumn{3}{c}{MMMU text} \\
\cmidrule(lr){2-4}
\cmidrule(lr){5-7}
\cmidrule(lr){8-10}
\cmidrule(lr){11-13}
\cmidrule(lr){14-16}
Visual
& MMB & MMMU & OKV
& MMB & MMMU & OKV
& MMB & MMMU & OKV
& MMB & MMMU & OKV
& MMB & MMMU & OKV \\
\midrule
Dense
& 67.52 & 28.47 & 41.19
& 67.52 & 28.47 & 41.19
& 67.52 & 28.47 & 41.19
& 67.52 & 28.47 & 41.19
& 67.52 & 28.47 & 41.19 \\
\midrule
\multicolumn{16}{l}{\textit{SparseGPT}} \\
MMB
& 58.86 & 27.25 & 35.54
& 60.98 & 27.98 & 35.91
& 58.49 & 27.79 & 37.28
& 64.70 & 27.97 & \textbf{35.89}
& 59.76 & 27.47 & 35.94 \\
MMMU
& 59.58 & \textbf{27.49} & 34.96
& 61.89 & 27.97 & 35.46
& 59.76 & 27.85 & 37.01
& 65.05 & \textbf{28.15} & 35.59
& 60.08 & \textbf{27.59} & 35.56 \\
OKV
& 59.55 & 27.26 & 34.40
& \textbf{62.51} & \textbf{28.08} & 35.63
& \textbf{60.36} & \textbf{28.03} & 37.11
& 65.03 & 27.95 & 34.70
& 60.15 & 27.43 & 36.12 \\
CC3M
& \textbf{60.15} & 27.31 & \textbf{35.90}
& 62.30 & 28.04 & \textbf{36.34}
& 60.08 & 27.90 & \textbf{37.63}
& \textbf{65.51} & 27.97 & 35.85
& \textbf{61.24} & 27.50 & \textbf{36.50} \\
\midrule
\multicolumn{16}{l}{\textit{Wanda}} \\
MMB
& 52.71 & 25.59 & 34.11
& 54.01 & 26.22 & 35.60
& \textbf{52.71} & 26.08 & 36.03
& 54.65 & 25.94 & 35.08
& 54.05 & 26.07 & 33.38 \\
MMMU
& 52.81 & 25.50 & 33.33
& 54.22 & 26.13 & 34.83
& 52.39 & \textbf{26.21} & 35.26
& 54.45 & \textbf{26.12} & 34.21
& 54.23 & \textbf{26.69} & 34.37 \\
OKV
& \textbf{52.88} & 25.42 & \textbf{34.51}
& \textbf{54.33} & 26.02 & \textbf{35.97}
& 52.46 & \textbf{26.21} & \textbf{36.52}
& \textbf{54.84} & 25.94 & 35.38
& \textbf{54.56} & 26.02 & \textbf{34.69} \\
CC3M
& 52.51 & \textbf{25.76} & \textbf{34.51}
& \textbf{54.33} & \textbf{26.27} & 35.96
& 52.14 & 26.13 & 36.45
& 54.29 & 25.94 & \textbf{35.46}
& 54.03 & 26.23 & 34.64 \\
\bottomrule
\end{tabular}
\caption{Text-calibration transfer on BLIP-2 FlanT5-XL at 50\% sparsity with 128 samples. Accuracy (\%) is reported on MMBench (MMB), MMMU, and OK-VQA (OKV) across four visual calibration sources and five text calibration sources under SparseGPT and Wanda. Bold marks the best visual source for each benchmark within each text source and pruning method.}
\label{tab:sparsegpt-wanda-text-calibration}
\end{table*}

We evaluate five VLM backbones spanning frozen and multimodally adapted language models across four multimodal benchmarks, beginning with detailed analyses on BLIP-2 FlanT5-XL and Qwen2-VL-7B and extending to LLaVA-NeXT-8B, Qwen3-VL-8B, and Cosmos3-Edge. BLIP-2 runs on two NVIDIA RTX 4090 GPUs (24 GB each), and larger VLMs run on eight NVIDIA L20 GPUs (46 GB each). Below, we detail our setup, test task-matched source selection, compare joint and factorized streams, isolate what governs stream preference across five backbones and a controlled weight-restoration test, analyze module-specific source sensitivity with diversity and domain-shift controls, and verify robustness across sparsity levels, calibration budgets, and ChartQA.

\subsection{Setups}

\paragraph{Datasets.}
We evaluate on three core multimodal question-answering benchmarks, namely MMBench \citep{liu2024mmbench}, MMMU \citep{yue2024mmmu}, and OK-VQA \citep{marino2019okvqa}. MMBench covers broad multimodal perception and reasoning, MMMU tests college-level multidisciplinary knowledge, and OK-VQA requires external knowledge beyond the image. All three also serve as calibration sources across all five backbones. To test generalization beyond natural-image QA, we add ChartQA \citep{masry2022chartqa} as both an evaluation benchmark and a calibration source on Qwen3-VL-8B.

For BLIP-2, we additionally use CC3M \citep{sharma2018conceptualcaptions} as a fourth multimodal calibration source and include C4 \citep{raffel2020t5} as a text-only source in the module-specific analysis. These datasets approximate the pretraining distributions of the two BLIP-2 modules: the image portion of CC3M was included without captions in the masked-image-modeling pretraining mixture of EVA \citep{fang2023eva}, which initialized the EVA-CLIP vision encoder \citep{sun2023evaclip} adopted by BLIP-2, while C4 is the pretraining corpus of FlanT5 \citep{raffel2020t5}. To evaluate vision-side calibration under substantial domain shift, we also calibrate the Qwen3-VL-8B vision encoder on DomainNet Real, Sketch, and Clipart \citep{peng2019domainnet} with matched classes and sample counts. Together, these datasets span diverse input distributions, visual styles, and reasoning formats across calibration and evaluation.

\paragraph{Models and Implementation Details.}
We evaluate five VLM backbones arranged along the structural axis of multimodal language-model adaptation. BLIP-2 FlanT5-XL \citep{li2023blip2,chung2024scaling} represents the frozen-LLM paradigm, comprising a ViT vision encoder, a Q-Former connector, and a FlanT5-XL language model that remains frozen during multimodal training. Four backbones represent the multimodally adapted LLM paradigm, in which the language model is trained jointly with visual tokens, namely Qwen2-VL-7B \citep{wang2024qwen2vl}, LLaVA-NeXT-8B \citep{liu2024llavanext}, Qwen3-VL-8B \citep{bai2025qwen3vl}, and Cosmos3-Edge \citep{nvidia2026cosmos3}.

Following prior work \citep{sung2024ecoflap,lee2025tamp}, our default setting adopts $50\%$ unstructured sparsity with $128$ randomly sampled calibration examples. On BLIP-2 and Cosmos3-Edge, we evaluate SparseGPT, Wanda, TAMP, and ATV, where SparseGPT and Wanda prune both $V$ and $L$ while keeping $C$ fixed, whereas TAMP and ATV follow their original settings and prune only $L$. On Qwen2-VL-7B, LLaVA-NeXT-8B, and Qwen3-VL-8B, we evaluate TAMP and ATV under the same $L$-only pruning scope. Under joint calibration, paired image--text samples pass through the full model, whereas under factorized calibration, SparseGPT and Wanda collect $S_V$ from images and $S_L$ from text separately, and TAMP and ATV feed text alone to $L$ while leaving $V$ unchanged. Within each stream comparison, both conditions use identical underlying image--text examples, fixing sparsity, calibration source, and sample count while varying only whether visual tokens enter $L$.\ifdefined\isArxiv\ Complete per-benchmark matrices for LLaVA-NeXT-8B, Qwen3-VL-8B, Cosmos3-Edge, and all robustness ablations appear in the Appendix.\fi

\subsection{Calibration Source}

Task-matched calibration fails to reliably yield the best pruned accuracy across either backbone (Tables~\ref{tab:calibration-matrix-joint-factorized} and \ref{tab:qwen2vl-atv-tamp-calibration}). If task matching were a reliable selection rule, the diagonal source would consistently dominate each target benchmark. Instead, it ranks first in only 4 of 12 comparisons on BLIP-2 under joint calibration (compared with 9 of 12 under factorization) and 3 of 6 on Qwen2-VL-7B under both streams. Even where task matching appears more competitive under factorized BLIP-2, that tendency does not transfer across architectures or calibration streams\ifdefined\isArxiv, and off-diagonal sources similarly win across LLaVA-NeXT-8B, Qwen3-VL-8B, and Cosmos3-Edge in the Appendix\fi. Calibration quality therefore depends not on target-task identity alone, but on its interaction with model architecture, pruning criterion, and calibration stream.

\begin{table*}[t]
\centering
\small
\setlength{\tabcolsep}{5pt}
\begin{tabular}{l cccc cccc}
\toprule
& \multicolumn{4}{c}{ATV}
& \multicolumn{4}{c}{TAMP} \\
\cmidrule(lr){2-5}
\cmidrule(lr){6-9}
Calibration source
& MMBench & MMMU & OK-VQA & Avg.
& MMBench & MMMU & OK-VQA & Avg. \\
\midrule
Dense model
& 78.69 & 51.56 & 62.33 & 64.19
& 78.69 & 51.56 & 62.33 & 64.19 \\
\midrule
\multicolumn{9}{l}{\textit{Joint calibration}} \\
MMBench
& \textbf{76.98} & \textbf{47.33} & 57.12 & \textbf{60.48}
& 76.12 & \textbf{46.00} & 55.78 & 59.30 \\
MMMU
& 76.72 & 47.11 & 56.98 & 60.27
& 76.20 & 45.67 & 56.33 & \textbf{59.40} \\
OK-VQA
& 76.63 & 45.67 & \textbf{58.06} & 60.12
& \textbf{76.72} & 44.33 & \textbf{57.03} & 59.36 \\
\midrule
\multicolumn{9}{l}{\textit{Factorized calibration}} \\
MMBench
& \textbf{76.72} & \textbf{47.00} & \textbf{57.30} & \textbf{60.34}
& \textbf{75.60} & 44.67 & \textbf{55.97} & 58.75 \\
MMMU
& 75.43 & 46.33 & 56.56 & 59.44
& 75.34 & \textbf{46.11} & 55.53 & \textbf{58.99} \\
OK-VQA
& 75.34 & 45.00 & 56.85 & 59.06
& 75.43 & 45.44 & 55.27 & 58.71 \\
\bottomrule
\end{tabular}
\caption{Joint and factorized calibration on Qwen2-VL-7B at 50\% sparsity with 128 samples. Accuracy (\%) is reported under ATV and TAMP across three calibration sources and three evaluation benchmarks. Avg.\ denotes the mean across evaluation benchmarks, and bold marks the best calibration source in each column within each pruning method and calibration stream.}
\label{tab:qwen2vl-atv-tamp-calibration}
\end{table*}

\subsection{Calibration Stream}

Joint and factorized calibration produce opposing accuracy trends on BLIP-2 FlanT5-XL and Qwen2-VL-7B (Tables~\ref{tab:calibration-matrix-joint-factorized} and \ref{tab:qwen2vl-atv-tamp-calibration}). On BLIP-2, factorized calibration wins $35$ of $48$ comparisons and raises average accuracy from 38.46\% to 40.18\% ($+1.71$), lifting SparseGPT from 39.00\% to 42.00\% ($+3.00$), TAMP from 37.86\% to 40.36\% ($+2.50$), and Wanda from 37.09\% to 38.56\% ($+1.47$), while leaving ATV nearly unchanged (39.91\% to 39.80\%).

The aggregate trend reverses on Qwen2-VL-7B, where joint calibration wins $14$ of $18$ comparisons and lifts average accuracy from 59.22\% to 59.82\% ($+0.61$), improving both ATV (59.61\% to 60.29\%, $+0.67$) and TAMP (58.82\% to 59.35\%, $+0.54$). Restricting BLIP-2 to the same two $L$-only methods still favors factorization in $15$ of $24$ comparisons (38.89\% to 40.08\%, $+1.19$), ruling out pruning-scope differences as the cause and showing that calibration stream choice is inherently model-dependent.

\subsection{Cross-Backbone Generalization and What Governs Stream Preference}

To determine whether this reversal reflects an isolated two-model contrast or a general architectural rule, we extend the stream comparison to five VLM backbones and run a controlled weight-restoration test.

\begin{table*}[t]
\centering
\small
\setlength{\tabcolsep}{6pt}
\begin{tabular}{l l l c c c l}
\toprule
Backbone & LLM & Methods (Scope) & Joint (\%) & Fact. (\%) & $\Delta_{\mathrm{J}-\mathrm{F}}$ (Wins) & Preferred \\
\midrule
BLIP-2 FlanT5-XL & Frozen & All 4 ($V{+}L$, $L$) & 38.46 & \textbf{40.18} & $-1.71$ (35/48) & Factorized \\
BLIP-2 FlanT5-XL & Frozen & TAMP, ATV ($L$) & 38.89 & \textbf{40.08} & $-1.19$ (15/24) & Factorized \\
\midrule
Qwen2-VL-7B & Adapted & TAMP, ATV ($L$) & \textbf{59.82} & 59.22 & $+0.61$ (14/18) & Joint \\
LLaVA-NeXT-8B & Adapted & TAMP, ATV ($L$) & \textbf{52.21} & 51.81 & $+0.39$ (12/18) & Joint \\
Qwen3-VL-8B & Adapted & TAMP, ATV ($L$) & \textbf{57.55} & 56.68 & $+0.88$ (17/18) & Joint \\
Cosmos3-Edge & Adapted & All 4 ($V{+}L$, $L$) & \textbf{40.26} & 35.76 & $+4.50$ (31/36) & Joint \\
\bottomrule
\end{tabular}
\caption{Cross-backbone comparison of joint and factorized calibration across five VLMs at 50\% sparsity with 128 calibration samples, averaged over MMBench, MMMU, and OK-VQA. LLM indicates whether the language model remained frozen or underwent multimodal adaptation, and All 4 denotes SparseGPT and Wanda ($V{+}L$) plus TAMP and ATV ($L$). Wins count matched comparisons favoring the preferred stream.\ifdefined\isArxiv\ Full per-benchmark matrices for the additional backbones appear in the Appendix.\fi}
\label{tab:five-backbone-summary}
\end{table*}

\paragraph{Five-Backbone Comparison.}
Across all five evaluated VLM backbones, the preferred calibration stream aligns cleanly with whether the language model underwent multimodal adaptation during training (Table~\ref{tab:five-backbone-summary}). While frozen-LLM BLIP-2 favors factorized calibration, every backbone with a multimodally adapted language model consistently favors joint calibration. Beyond Qwen2-VL-7B, joint calibration raises three-benchmark accuracy on LLaVA-NeXT-8B from 51.81\% to 52.21\% (12 of 18 wins across TAMP and ATV), on Qwen3-VL-8B from 56.68\% to 57.55\% (17 of 18 wins, with gains of $0.79$ under ATV and $0.96$ under TAMP), and on Cosmos3-Edge from 35.76\% to 40.26\% (31 of 36 wins across all four methods, including gains of $1.49$ on SparseGPT, $0.33$ on Wanda, $2.00$ on ATV, and $14.18$ on TAMP).

\begin{table}[t]
\centering
\small
\setlength{\tabcolsep}{4.5pt}
\begin{tabular}{l ccc}
\toprule
Method & Adapted LLM & Restored Text LLM & Shift \\
\midrule
Wanda & $+0.09$ & $+6.88$ & $+6.79$ \\
TAMP & $-1.13$ & $+0.10$ & $+1.23$ \\
ATV & $+0.76$ & $+1.70$ & $+0.94$ \\
\bottomrule
\end{tabular}
\caption{Controlled LLM weight-restoration test on LLaVA-NeXT-8B calibrated on MMBench at 50\% sparsity with 128 samples. Entries report three-benchmark mean $\Delta_{\mathrm{fact}-\mathrm{joint}}$ (Factorized minus Joint). Positive shifts indicate stronger preference for factorized calibration after restoring the original text-only LLM weights.}
\label{tab:llava-weight-restoration}
\end{table}

\paragraph{Controlled LLM Weight-Restoration Test.}
Restoring pretrained text-only LLM weights inside LLaVA-NeXT-8B shifts all three evaluated pruning methods toward factorized calibration, isolating multimodal LLM adaptation from structural confounds (Table~\ref{tab:llava-weight-restoration}). Cross-model comparisons alone can confound LLM adaptation with differences in backbone architecture, vision encoder, projector design, or visual-token count. Holding all of those components, calibration examples, and visual-token counts fixed while replacing only the fine-tuned LLM weights with the original text-only weights increases $\Delta_{\mathrm{fact}-\mathrm{joint}}$ across all three criteria: from $+0.09$ to $+6.88$ under Wanda (where pruned accuracy rises from 26.23\% under joint calibration to 33.11\% under factorization), from $-1.13$ to $+0.10$ under TAMP, and from $+0.76$ to $+1.70$ under ATV. Because fixed structural factors cannot explain this shift, these results support multimodal LLM adaptation as a primary driver of stream preference, while we treat the post hoc restoration as controlled supporting evidence rather than a full retraining ablation.

\paragraph{Practical Stream-Selection Guideline.}
Together, the five-backbone evaluation and controlled weight-restoration test yield an actionable rule known before pruning without validation sweeps: use factorized calibration when the language model remained frozen during multimodal training, and prefer joint calibration when the language model itself underwent multimodal adaptation to visual tokens.

\subsection{Module-Specific Calibration Sources}

Varying image and text sources independently under factorized BLIP-2 confirms that the language module is substantially more source-sensitive than the vision encoder (Table~\ref{tab:sparsegpt-wanda-text-calibration}). Changing the visual source induces an average performance range of only $0.87$ points for SparseGPT and $0.67$ points for Wanda, compared with $2.82$ and $1.69$ points when changing the text source. Although the best visual source varies by method, macro-average spreads across visual sources stay narrow ($0.56$ and $0.33$ points), and replacing OK-VQA images with CC3M images under Wanda shifts the $15$ matched scores by only $0.19$ points on average (at most $0.55$ points).

Text calibration produces far stronger differentiation. Aggregated across pruning methods, visual sources, and evaluation benchmarks, macro-average accuracy rises from $39.08\%$ under C4 text to $39.76\%$ under MMMU, $39.91\%$ under OK-VQA, $40.29\%$ under CC3M, and $40.69\%$ under MMBench text. Notably, CC3M outperforms C4 in all $24$ matched comparisons, MMBench does so in $23$ of $24$, and C4 is never the best text source in any setting.

\paragraph{Controlling for Source Diversity.}
Representation-space dispersion analysis rules out dataset diversity as the cause of this module asymmetry. A potential confound is that the evaluated text corpora might be more diverse than the natural-image sets. Quantifying source dispersion in the LLM input space of Qwen2-VL-7B and Qwen3-VL-8B reveals the opposite: image sources are more dispersed than text sources on both models, with per-benchmark mean $\mathrm{MMD}^2$ coefficients of variation of $0.70$ for visual inputs versus $0.37$ (Qwen2-VL-7B) and $0.36$ (Qwen3-VL-8B) for text inputs, and mean kNN-5 ranges of $0.15$ and $0.10$ versus $0.04$ and $0.05$. Because image sources span wider representation gaps yet induce far smaller accuracy shifts, the sensitivity gap reflects module behavior rather than source diversity.

\paragraph{Cross-Architecture and Domain-Shift Validation.}
Both halves of this module asymmetry hold beyond BLIP-2 and natural-image benchmarks. Calibrating the Qwen3-VL-8B vision encoder under Wanda (50\% sparsity, 128 samples) on DomainNet Real, Sketch, and Clipart with matched classes and sample counts yields three-benchmark accuracies of 61.17\%, 60.37\%, and 59.97\%, a span of only 1.20 points despite shifting from photographs to line drawings and stylized art. Conversely, calibrating LLaVA-NeXT-8B (50\% sparsity, 128 samples) with CC3M captions instead of length-matched C4 text lifts MMMU accuracy from 35.67\% to 36.89\% under ATV and from 32.89\% to 35.33\% under TAMP. Vision calibration thus remains broadly robust even under strong domain shift, whereas language calibration consistently benefits from visually grounded text over generic web text.

\subsection{Robustness Across Sparsity, Calibration Budget, and ChartQA}

Finally, we verify that our calibration-stream findings hold beyond the default 50\% sparsity, 128-sample, natural-image QA setting (Table~\ref{tab:robustness-summary}).

\begin{table}[t]
\centering
\small
\setlength{\tabcolsep}{3.5pt}
\begin{tabular}{l l ccc}
\toprule
Setting & Method & Fact. (\%) & Joint (\%) & $\Delta_{\mathrm{J}-\mathrm{F}}$ \\
\midrule
\multicolumn{5}{l}{\textit{Sparsity (Qwen2-VL-7B, 128 samples)}} \\
40\% sparsity & ATV & 62.68 & \textbf{62.87} & $+0.19$ \\
40\% sparsity & TAMP & 62.03 & \textbf{62.28} & $+0.25$ \\
60\% sparsity & ATV & 53.63 & \textbf{54.37} & $+0.74$ \\
60\% sparsity & TAMP & 51.96 & \textbf{53.98} & $+2.03$ \\
\midrule
\multicolumn{5}{l}{\textit{Calibration budget (Qwen2-VL-7B, 50\% sparsity)}} \\
64 samples & Avg. (2) & 59.48 & \textbf{59.69} & $+0.22$ \\
128 samples & Avg. (2) & 59.22 & \textbf{59.82} & $+0.61$ \\
256 samples & Avg. (2) & 59.83 & \textbf{60.22} & $+0.39$ \\
\midrule
\multicolumn{5}{l}{\textit{Chart reasoning (Qwen3-VL-8B, 50\%, 128 samples)}} \\
ChartQA (8/8) & Avg. (2) & 68.13 & \textbf{70.08} & $+1.95$ \\
\bottomrule
\end{tabular}
\caption{Robustness of joint versus factorized calibration across sparsity levels (40\% and 60\%), calibration budgets (64, 128, and 256 samples) on Qwen2-VL-7B, and ChartQA evaluation on Qwen3-VL-8B (winning all 8 of 8 source--method pairs). Avg.\ (2) averages ATV and TAMP.}
\label{tab:robustness-summary}
\end{table}

\paragraph{Sparsity Levels and Calibration Budgets.}
Higher sparsity amplifies the cost of choosing a mismatched calibration stream, whereas larger calibration budgets narrow the gap without closing it. On Qwen2-VL-7B with 128 samples, joint calibration stays ahead at 40\% sparsity under both ATV (62.68\% to 62.87\%) and TAMP (62.03\% to 62.28\%), and widens its margin substantially at 60\% sparsity under ATV (53.63\% to 54.37\%, 7 of 9 wins) and TAMP (51.96\% to 53.98\%, 9 of 9 wins). Varying the calibration budget at 50\% sparsity keeps joint calibration ahead across 64 samples (59.48\% to 59.69\%, 10 of 18 wins), 128 samples (59.22\% to 59.82\%, 14 of 18 wins), and 256 samples (59.83\% to 60.22\%, 12 of 18 wins).

\paragraph{Generalization to Chart Reasoning.}
The same stream preference transfers beyond natural-image QA to structured chart comprehension. On Qwen3-VL-8B evaluated on ChartQA across all four calibration sources (MMBench, MMMU, OK-VQA, and ChartQA) and both pruning methods (ATV and TAMP), joint calibration wins all 8 of 8 comparisons, raising ChartQA accuracy from 68.13\% to 70.08\% and lifting four-benchmark accuracy across all 32 comparisons from 59.32\% to 60.52\% (29 wins).\ifdefined\isArxiv\ Complete per-source and per-benchmark results for all robustness experiments appear in the Appendix.\fi

\section{Conclusion}

We revisit calibration as an underexplored design dimension orthogonal to pruning criteria in VLM weight pruning. Across five VLM backbones, four pruning methods, and four benchmarks, our results show that task matching is unreliable, that multimodal adaptation of the language model governs whether joint or factorized calibration is preferable, and that vision and language modules exhibit distinct source sensitivities beyond dataset diversity. Together, these findings turn calibration into a practical pre-pruning design choice for compressing multimodal models.

\section*{Acknowledgments}
This work was supported in part by the National Natural Science Foundation of China (Grant No. 92467204 and 62472249), and the Shenzhen Science and Technology Program (Grant No. KJZD20240903102300001).

\bibliography{aaai2027}

\onecolumn
\raggedbottom
\appendix
\setcounter{table}{0}
\renewcommand{\thetable}{A\arabic{table}}
\setcounter{figure}{0}
\renewcommand{\thefigure}{A\arabic{figure}}
\renewcommand{\topfraction}{0.92}
\renewcommand{\bottomfraction}{0.85}
\renewcommand{\textfraction}{0.07}
\renewcommand{\floatpagefraction}{0.80}
\captionsetup[subfigure]{font=small,skip=3pt}
\begin{center}
\rule{\textwidth}{1.2pt}\\[0.55em]
{\LARGE\bf Appendix}\\[0.35em]
\rule{\textwidth}{0.6pt}
\end{center}
\vspace{0.4em}

\section{Additional Pruning Results and Controls on BLIP-2}
\label{app:blip2-controls}

This appendix provides complete per-benchmark matrices across additional pruning criteria and backbones, sparsity and calibration-budget ablations, input-space proximity and activation-drift records, and calibration-source heatmaps.

\subsection{ECoFLaP Calibration-Source Results}

Table~\ref{tab:app-ecoflap} reports ECoFLaP accuracy on BLIP-2 FlanT5-XL under the default 50\% sparsity and 128-sample setup. Consistent with SparseGPT, Wanda, TAMP, and ATV in the main paper, task-matched calibration does not consistently dominate, as MMBench calibration achieves the best accuracy on all three benchmarks.

\begin{table}[htbp]
\centering
\small
\renewcommand{\arraystretch}{1.08}
\setlength{\tabcolsep}{0pt}
\begin{tabular*}{0.68\textwidth}{@{\extracolsep{\fill}} l ccc}
\toprule
Calibration Source & MMBench & MMMU & OK-VQA \\
\midrule
MMBench & \textbf{52.66} & \textbf{25.64} & \textbf{36.92} \\
MMMU & 50.85 & 25.16 & 34.19 \\
OK-VQA & 46.94 & 24.77 & 35.74 \\
CC3M & 47.15 & 24.76 & 35.11 \\
\bottomrule
\end{tabular*}
\caption{ECoFLaP accuracy (\%) on BLIP-2 FlanT5-XL (50\% sparsity, 128 samples) across four calibration sources. Bold marks the best source per benchmark.}
\label{tab:app-ecoflap}
\end{table}

\subsection{Replacing Paired Text with C4 Under Joint Calibration}

Table~\ref{tab:app-joint-c4} separates textual-source replacement from module factorization by keeping the shared multimodal forward stream while replacing paired texts with independently sampled C4 passages. Task-matched visual sources rank first in only 6 of 15 method--benchmark pairs, and visual-source spreads on MMBench reach 9.17 points for SparseGPT and 7.58 points for ECoFLaP, showing that changing the text source inside a shared stream is not equivalent to factorized calibration.

\begin{table}[htbp]
\centering
\small
\renewcommand{\arraystretch}{1.08}
\setlength{\tabcolsep}{0pt}
\begin{tabular*}{\textwidth}{@{\extracolsep{\fill}} l ccc ccc ccc ccc ccc}
\toprule
& \multicolumn{3}{c}{SparseGPT}
& \multicolumn{3}{c}{Wanda}
& \multicolumn{3}{c}{TAMP}
& \multicolumn{3}{c}{ATV}
& \multicolumn{3}{c}{ECoFLaP} \\
\cmidrule(lr){2-4}\cmidrule(lr){5-7}\cmidrule(lr){8-10}\cmidrule(lr){11-13}\cmidrule(lr){14-16}
Visual & MMB & MMMU & OKV & MMB & MMMU & OKV & MMB & MMMU & OKV & MMB & MMMU & OKV & MMB & MMMU & OKV \\
\midrule
MMB & 55.86 & \textbf{26.92} & 36.45 & 50.82 & 25.18 & 33.63 & 52.97 & \textbf{26.29} & 38.30 & \textbf{54.70} & 25.69 & \textbf{37.96} & 49.94 & 25.23 & 33.78 \\
MMMU & 50.13 & 25.95 & 35.59 & \textbf{51.42} & \textbf{25.24} & 32.68 & \textbf{54.17} & 26.06 & 37.23 & 53.75 & \textbf{26.20} & 37.16 & \textbf{51.63} & \textbf{25.56} & 34.28 \\
OKV & \textbf{59.30} & 26.77 & \textbf{37.24} & 50.40 & 25.02 & 34.25 & 51.95 & 24.54 & 37.90 & 52.85 & 25.66 & 37.33 & 44.05 & 24.39 & \textbf{35.51} \\
CC3M & 55.49 & 26.29 & 36.24 & 48.28 & 24.48 & \textbf{34.26} & 48.46 & 24.32 & \textbf{38.49} & 51.19 & 25.61 & 37.09 & 47.59 & 24.63 & 34.69 \\
\bottomrule
\end{tabular*}
\caption{Joint calibration with C4 text replacing paired text on BLIP-2 FlanT5-XL across five pruning methods (50\% sparsity, 128 samples). Dense accuracies are 67.52\% on MMBench (MMB), 28.47\% on MMMU, and 41.19\% on OK-VQA (OKV). Bold marks the best visual source per benchmark within each method.}
\label{tab:app-joint-c4}
\end{table}

\FloatBarrier
\section{Complete Per-Benchmark Results Across Additional Backbones}
\label{app:five-backbones}

\subsection{LLaVA-NeXT-8B}

Tables~\ref{tab:app-llavanext-sw} and \ref{tab:app-llavanext-ta} report the complete calibration results on LLaVA-NeXT-8B summarized in Table~\ref{tab:five-backbone-summary} of the main paper. Table~\ref{tab:app-llavanext-sw} reports joint calibration across SparseGPT and Wanda, while Table~\ref{tab:app-llavanext-ta} compares joint and factorized calibration under TAMP and ATV. Across both tables, off-diagonal calibration sources frequently rank first, and joint calibration outperforms factorization in 12 of 18 comparisons (average 52.21\% versus 51.81\%).

\begin{table}[htbp]
\centering
\small
\renewcommand{\arraystretch}{1.08}
\setlength{\tabcolsep}{0pt}
\begin{tabular*}{0.82\textwidth}{@{\extracolsep{\fill}} l ccc ccc}
\toprule
& \multicolumn{3}{c}{SparseGPT} & \multicolumn{3}{c}{Wanda} \\
\cmidrule(lr){2-4}\cmidrule(lr){5-7}
Calibration & MMBench & MMMU & OK-VQA & MMBench & MMMU & OK-VQA \\
\midrule
Dense model & 72.16 & 40.33 & 59.91 & 72.16 & 40.33 & 59.91 \\
\midrule
MMBench & \textbf{66.24} & \textbf{34.89} & \textbf{54.80} & \textbf{60.57} & 33.67 & \textbf{51.84} \\
MMMU & 62.97 & 34.00 & 53.02 & 58.08 & \textbf{36.56} & 50.88 \\
OK-VQA & 59.02 & 33.00 & 54.34 & 58.16 & 33.33 & 51.13 \\
\bottomrule
\end{tabular*}
\caption{Joint calibration accuracy (\%) for SparseGPT and Wanda on LLaVA-NeXT-8B (50\% sparsity, 128 samples). Bold marks the best calibration source per benchmark within each method.}
\label{tab:app-llavanext-sw}
\end{table}

\begin{table}[htbp]
\centering
\small
\renewcommand{\arraystretch}{1.08}
\setlength{\tabcolsep}{0pt}
\begin{tabular*}{0.82\textwidth}{@{\extracolsep{\fill}} l ccc ccc}
\toprule
& \multicolumn{3}{c}{TAMP} & \multicolumn{3}{c}{ATV} \\
\cmidrule(lr){2-4}\cmidrule(lr){5-7}
Calibration & MMBench & MMMU & OK-VQA & MMBench & MMMU & OK-VQA \\
\midrule
Dense model & 72.16 & 40.33 & 59.91 & 72.16 & 40.33 & 59.91 \\
\midrule
\multicolumn{7}{l}{\textit{Joint calibration}} \\
MMBench & \textbf{66.84} & 33.89 & 55.21 & \textbf{65.64} & \textbf{34.67} & \textbf{56.60} \\
MMMU & 66.49 & \textbf{34.67} & \textbf{56.31} & 65.55 & \textbf{34.67} & 56.06 \\
OK-VQA & 66.41 & 34.56 & 55.79 & 65.38 & 34.44 & 56.55 \\
\midrule
\multicolumn{7}{l}{\textit{Factorized calibration}} \\
MMBench & \textbf{67.18} & 33.22 & 54.24 & \textbf{65.55} & 34.22 & \textbf{56.73} \\
MMMU & 66.58 & 33.67 & \textbf{54.95} & 64.86 & \textbf{36.22} & 56.05 \\
OK-VQA & 64.52 & \textbf{35.44} & 54.29 & 64.35 & 35.67 & 54.92 \\
\bottomrule
\end{tabular*}
\caption{Joint and factorized calibration accuracy (\%) for TAMP and ATV on LLaVA-NeXT-8B (50\% sparsity, 128 samples). Bold marks the best calibration source per benchmark within each method and stream.}
\label{tab:app-llavanext-ta}
\end{table}

\subsection{Qwen3-VL-8B (Including ChartQA)}

Table~\ref{tab:app-qwen3vl-full} reports the complete four-source by four-benchmark matrix on Qwen3-VL-8B. Joint calibration outperforms factorized calibration in 17 of 18 comparisons on the core three benchmarks (57.55\% versus 56.68\%) and wins all 8 of 8 ChartQA comparisons (70.08\% versus 68.13\%), yielding 29 wins across all 32 evaluated combinations (60.52\% versus 59.32\%).

\begin{table}[htbp]
\centering
\small
\renewcommand{\arraystretch}{1.08}
\setlength{\tabcolsep}{0pt}
\begin{tabular*}{\textwidth}{@{\extracolsep{\fill}} l ccccc ccccc}
\toprule
& \multicolumn{5}{c}{ATV} & \multicolumn{5}{c}{TAMP} \\
\cmidrule(lr){2-6}\cmidrule(lr){7-11}
Calibration & MMB & MMMU & OKV & ChartQA & Avg. & MMB & MMMU & OKV & ChartQA & Avg. \\
\midrule
Dense model & 83.48 & 52.99 & 57.84 & 84.76 & 69.77 & 83.48 & 52.99 & 57.84 & 84.76 & 69.77 \\
\midrule
\multicolumn{11}{l}{\textit{Joint calibration}} \\
MMBench & \textbf{79.32} & \textbf{47.27} & 47.66 & 67.32 & \textbf{60.39} & \textbf{79.32} & 46.00 & 46.76 & 69.12 & 60.30 \\
MMMU & 78.07 & 46.51 & 46.53 & 69.24 & 60.09 & 78.84 & \textbf{47.40} & 46.22 & 69.48 & 60.49 \\
OK-VQA & 77.10 & 46.00 & \textbf{49.08} & 64.92 & 59.27 & 78.55 & 46.12 & \textbf{49.22} & 73.92 & \textbf{61.95} \\
ChartQA & 77.78 & 45.24 & 46.42 & \textbf{70.80} & 60.06 & 78.74 & 46.00 & 45.88 & \textbf{75.80} & 61.61 \\
\midrule
\multicolumn{11}{l}{\textit{Factorized calibration}} \\
MMBench & \textbf{78.94} & 45.62 & 47.62 & 65.16 & 59.33 & 77.39 & 45.87 & 45.70 & 67.28 & 59.06 \\
MMMU & 77.87 & \textbf{45.74} & 45.79 & 68.68 & \textbf{59.52} & \textbf{77.78} & \textbf{46.63} & 45.68 & 67.84 & 59.48 \\
OK-VQA & 76.04 & 44.73 & \textbf{48.06} & 64.56 & 58.35 & 76.52 & 46.38 & \textbf{47.83} & 67.72 & 59.61 \\
ChartQA & 75.85 & 43.58 & 46.45 & \textbf{69.92} & 58.95 & 76.23 & 44.98 & 45.91 & \textbf{73.88} & \textbf{60.25} \\
\bottomrule
\end{tabular*}
\caption{Complete joint and factorized calibration accuracy (\%) on Qwen3-VL-8B at 50\% sparsity with 128 calibration samples across MMBench (MMB), MMMU, OK-VQA (OKV), and ChartQA. Avg.\ denotes the four-benchmark mean, and bold marks the best calibration source in each column within each method and stream.}
\label{tab:app-qwen3vl-full}
\end{table}

\subsection{Cosmos3-Edge}

Table~\ref{tab:app-cosmos3-full} reports the complete four-method comparison on Cosmos3-Edge. Joint calibration outperforms factorized calibration in 31 of 36 comparisons across SparseGPT, Wanda, TAMP, and ATV, raising average accuracy from 35.76\% to 40.26\%, with particularly large protection under TAMP (36.11\% versus 21.93\%).

\begin{table}[htbp]
\centering
\small
\renewcommand{\arraystretch}{1.08}
\setlength{\tabcolsep}{0pt}
\begin{tabular*}{\textwidth}{@{\extracolsep{\fill}} l ccc ccc ccc ccc}
\toprule
& \multicolumn{3}{c}{SparseGPT} & \multicolumn{3}{c}{Wanda} & \multicolumn{3}{c}{TAMP} & \multicolumn{3}{c}{ATV} \\
\cmidrule(lr){2-4}\cmidrule(lr){5-7}\cmidrule(lr){8-10}\cmidrule(lr){11-13}
Calibration & MMB & MMMU & OKV & MMB & MMMU & OKV & MMB & MMMU & OKV & MMB & MMMU & OKV \\
\midrule
Dense model & 74.40 & 37.56 & 47.73 & 74.40 & 37.56 & 47.73 & 74.40 & 37.56 & 47.73 & 74.40 & 37.56 & 47.73 \\
\midrule
\multicolumn{13}{l}{\textit{Joint calibration}} \\
MMBench & \textbf{65.21} & 33.00 & 39.01 & \textbf{56.79} & \textbf{30.56} & 35.12 & \textbf{53.52} & 28.89 & 28.35 & \textbf{65.98} & \textbf{32.11} & \textbf{41.55} \\
MMMU & 56.36 & \textbf{33.33} & 35.51 & 48.80 & 28.44 & 30.00 & 51.46 & \textbf{29.78} & 30.10 & 61.77 & 31.89 & 37.47 \\
OK-VQA & 51.37 & 29.00 & \textbf{40.78} & 47.34 & 26.78 & \textbf{35.94} & 40.12 & 28.22 & \textbf{34.55} & 58.76 & 30.44 & 41.08 \\
\midrule
\multicolumn{13}{l}{\textit{Factorized calibration}} \\
MMBench & \textbf{65.03} & 30.78 & \textbf{38.57} & \textbf{57.04} & 27.56 & 33.10 & \textbf{25.34} & \textbf{28.44} & \textbf{19.26} & \textbf{64.09} & 28.67 & \textbf{39.24} \\
MMMU & 55.76 & \textbf{31.11} & 34.30 & 48.71 & \textbf{28.78} & 28.90 & 21.56 & 25.33 & 18.48 & 60.65 & 29.11 & 36.77 \\
OK-VQA & 51.72 & 27.00 & 35.86 & 49.83 & 27.56 & \textbf{35.27} & 16.24 & 25.00 & 17.72 & 55.93 & \textbf{30.11} & 38.51 \\
\bottomrule
\end{tabular*}
\caption{Complete joint and factorized calibration accuracy (\%) on Cosmos3-Edge (50\% sparsity, 128 samples) across four pruning methods, three calibration sources, and three evaluation benchmarks. Bold marks the best calibration source in each column within each method and stream.}
\label{tab:app-cosmos3-full}
\end{table}

\FloatBarrier
\section{Sparsity, Budget, Domain Shift, and Module Controls}
\label{app:ablations-and-controls}

\subsection{Sparsity and Calibration-Budget Ablations on Qwen2-VL-7B}

Tables~\ref{tab:app-qwen2vl-sparsity} and \ref{tab:app-qwen2vl-budget} provide the complete per-benchmark breakdown corresponding to Table~\ref{tab:robustness-summary} in the main paper. Joint calibration retains its advantage at 40\% sparsity, widens substantially at 60\% sparsity, and persists across 64 and 256 calibration examples.

\begin{table}[htbp]
\centering
\small
\renewcommand{\arraystretch}{1.08}
\setlength{\tabcolsep}{0pt}
\begin{tabular*}{\textwidth}{@{\extracolsep{\fill}} l cccc cccc}
\toprule
& \multicolumn{4}{c}{ATV} & \multicolumn{4}{c}{TAMP} \\
\cmidrule(lr){2-5}\cmidrule(lr){6-9}
Calibration & MMBench & MMMU & OK-VQA & Avg. & MMBench & MMMU & OK-VQA & Avg. \\
\midrule
\multicolumn{9}{l}{\textit{40\% sparsity, joint calibration}} \\
MMBench & \textbf{78.74} & \textbf{49.94} & 61.17 & \textbf{63.28} & \textbf{78.36} & \textbf{49.56} & 59.66 & \textbf{62.53} \\
MMMU & 78.16 & 49.17 & 61.06 & 62.80 & 77.87 & 48.67 & \textbf{59.94} & 62.16 \\
OK-VQA & 77.10 & 49.17 & \textbf{61.33} & 62.53 & 78.16 & 48.41 & 59.87 & 62.15 \\
\midrule
\multicolumn{9}{l}{\textit{40\% sparsity, factorized calibration}} \\
MMBench & \textbf{78.65} & 48.92 & \textbf{61.40} & \textbf{62.99} & \textbf{77.68} & 47.90 & 59.30 & 61.63 \\
MMMU & 78.45 & 48.16 & 61.28 & 62.63 & \textbf{77.68} & \textbf{50.19} & 59.12 & \textbf{62.33} \\
OK-VQA & 77.00 & \textbf{49.30} & 60.94 & 62.41 & 77.29 & 49.17 & \textbf{59.92} & 62.13 \\
\midrule
\multicolumn{9}{l}{\textit{60\% sparsity, joint calibration}} \\
MMBench & 72.56 & 42.31 & 48.27 & \textbf{54.38} & 71.88 & 41.17 & 45.52 & 52.86 \\
MMMU & \textbf{73.33} & \textbf{42.69} & 47.12 & \textbf{54.38} & \textbf{73.04} & \textbf{43.07} & 46.64 & 54.25 \\
OK-VQA & 72.37 & 39.64 & \textbf{51.08} & 54.36 & 72.85 & 42.06 & \textbf{49.59} & \textbf{54.83} \\
\midrule
\multicolumn{9}{l}{\textit{60\% sparsity, factorized calibration}} \\
MMBench & \textbf{72.85} & 41.93 & 48.13 & \textbf{54.30} & 70.34 & 40.15 & 44.91 & 51.80 \\
MMMU & 71.79 & \textbf{42.06} & 46.90 & 53.58 & \textbf{71.21} & \textbf{40.79} & 45.23 & \textbf{52.41} \\
OK-VQA & 70.05 & 39.64 & \textbf{49.36} & 53.02 & 70.72 & 38.37 & \textbf{45.88} & 51.66 \\
\bottomrule
\end{tabular*}
\caption{Joint and factorized calibration accuracy (\%) on Qwen2-VL-7B at 40\% and 60\% sparsity with 128 calibration samples. Bold marks the best calibration source per benchmark within each sparsity level, method, and stream.}
\label{tab:app-qwen2vl-sparsity}
\end{table}

\begin{table}[htbp]
\centering
\small
\renewcommand{\arraystretch}{1.08}
\setlength{\tabcolsep}{0pt}
\begin{tabular*}{\textwidth}{@{\extracolsep{\fill}} l cccc cccc}
\toprule
& \multicolumn{4}{c}{ATV} & \multicolumn{4}{c}{TAMP} \\
\cmidrule(lr){2-5}\cmidrule(lr){6-9}
Calibration & MMBench & MMMU & OK-VQA & Avg. & MMBench & MMMU & OK-VQA & Avg. \\
\midrule
\multicolumn{9}{l}{\textit{64 samples, joint calibration}} \\
MMBench & \textbf{76.37} & 45.78 & 57.02 & 59.72 & 76.89 & \textbf{46.33} & 55.96 & \textbf{59.73} \\
MMMU & 76.03 & \textbf{47.44} & 56.73 & \textbf{60.07} & 76.12 & 45.67 & 56.42 & 59.40 \\
OK-VQA & \textbf{76.37} & 45.33 & \textbf{57.72} & 59.81 & \textbf{77.15} & 44.11 & \textbf{56.98} & 59.41 \\
\midrule
\multicolumn{9}{l}{\textit{64 samples, factorized calibration}} \\
MMBench & \textbf{76.20} & 46.67 & 57.14 & 60.00 & 75.86 & 46.11 & \textbf{55.53} & 59.17 \\
MMMU & 75.69 & \textbf{47.78} & 57.09 & \textbf{60.18} & \textbf{76.29} & \textbf{47.11} & 55.14 & \textbf{59.51} \\
OK-VQA & 74.74 & 46.44 & \textbf{57.38} & 59.52 & 75.95 & 44.22 & 55.22 & 58.46 \\
\midrule
\multicolumn{9}{l}{\textit{256 samples, joint calibration}} \\
MMBench & \textbf{78.64} & 44.83 & 57.34 & 60.27 & 78.01 & 45.14 & 56.22 & 59.79 \\
MMMU & 78.52 & \textbf{47.34} & 56.60 & \textbf{60.82} & \textbf{78.39} & \textbf{47.34} & 55.65 & \textbf{60.46} \\
OK-VQA & 78.13 & 44.83 & \textbf{57.74} & 60.23 & \textbf{78.39} & 43.57 & \textbf{57.27} & 59.74 \\
\midrule
\multicolumn{9}{l}{\textit{256 samples, factorized calibration}} \\
MMBench & \textbf{78.90} & 45.61 & 57.23 & \textbf{60.58} & 77.11 & 45.14 & 55.60 & 59.28 \\
MMMU & 78.01 & \textbf{46.55} & 56.57 & 60.38 & \textbf{77.88} & 45.14 & \textbf{55.96} & \textbf{59.66} \\
OK-VQA & 76.85 & 45.14 & \textbf{57.50} & 59.83 & 76.85 & \textbf{45.30} & 55.68 & 59.28 \\
\bottomrule
\end{tabular*}
\caption{Joint and factorized calibration accuracy (\%) on Qwen2-VL-7B at 50\% sparsity with 64 and 256 calibration samples. Bold marks the best calibration source per benchmark within each budget, method, and stream.}
\label{tab:app-qwen2vl-budget}
\end{table}

\subsection{Domain Shift, Language Transfer, and Weight Restoration}

Tables~\ref{tab:app-domainnet}--\ref{tab:app-wanda-restoration-detail} report the per-benchmark details for DomainNet visual-encoder calibration on Qwen3-VL-8B, length-matched C4 versus CC3M text calibration on LLaVA-NeXT-8B, and the Wanda breakdown in the controlled LLaVA-NeXT-8B LLM weight-restoration experiment.

\begin{table}[htbp]
\centering
\small
\renewcommand{\arraystretch}{1.08}
\setlength{\tabcolsep}{0pt}
\begin{tabular*}{0.68\textwidth}{@{\extracolsep{\fill}} l cccc}
\toprule
Domain & MMBench & MMMU & OK-VQA & Avg. \\
\midrule
Real & 79.98 & 51.11 & 52.41 & 61.17 \\
Sketch & 78.35 & 51.44 & 51.32 & 60.37 \\
Clipart & 77.66 & 51.00 & 51.24 & 59.97 \\
\bottomrule
\end{tabular*}
\caption{Vision-encoder calibration accuracy (\%) of Qwen3-VL-8B with Wanda (50\% sparsity, 128 samples) across DomainNet domains.}
\label{tab:app-domainnet}
\end{table}

\begin{table}[htbp]
\centering
\small
\renewcommand{\arraystretch}{1.08}
\setlength{\tabcolsep}{0pt}
\begin{tabular*}{0.68\textwidth}{@{\extracolsep{\fill}} ll ccc}
\toprule
Method & Text Source & MMBench & MMMU & OK-VQA \\
\midrule
ATV & Short C4 & 64.60 & 35.67 & 56.12 \\
ATV & CC3M & 64.00 & \textbf{36.89} & 55.30 \\
\midrule
TAMP & Short C4 & 64.60 & 32.89 & 54.67 \\
TAMP & CC3M & 63.66 & \textbf{35.33} & 54.34 \\
\bottomrule
\end{tabular*}
\caption{Language-side calibration accuracy (\%) comparing length-matched C4 (Short C4) against CC3M on LLaVA-NeXT-8B (50\% sparsity, 128 samples).}
\label{tab:app-llava-text-source}
\end{table}

\begin{table}[htbp]
\centering
\small
\renewcommand{\arraystretch}{1.08}
\setlength{\tabcolsep}{0pt}
\begin{tabular*}{0.82\textwidth}{@{\extracolsep{\fill}} ll cccc}
\toprule
LLM Weights & Pruning Setting & MMBench & MMMU & OK-VQA & Avg. \\
\midrule
Adapted LLM & Dense & 71.79 & 39.14 & 59.87 & 56.93 \\
Adapted LLM & Wanda Joint & 65.41 & 33.80 & 55.37 & 51.53 \\
Adapted LLM & Wanda Factorized & 65.80 & 32.53 & 56.51 & 51.61 \\
\midrule
Restored Text LLM & Dense & 49.47 & 39.01 & 35.60 & 41.36 \\
Restored Text LLM & Wanda Joint & 24.35 & 33.04 & 21.30 & 26.23 \\
Restored Text LLM & Wanda Factorized & 33.53 & 33.55 & 32.25 & 33.11 \\
\bottomrule
\end{tabular*}
\caption{Per-benchmark Wanda accuracy (\%) in the controlled LLM weight-restoration test on LLaVA-NeXT-8B calibrated on MMBench (50\% sparsity, 128 samples).}
\label{tab:app-wanda-restoration-detail}
\end{table}

\FloatBarrier
\section{Input-Space Proximity and Activation Drift Details}
\label{app:similarity-and-drift}

Tables~\ref{tab:app-sim-qwen2vl} and \ref{tab:app-sim-qwen3vl} report the full representation-space proximity metrics (centroid cosine, $\mathrm{MMD}^2$, and kNN-5) paired with post-pruning joint activation $\ell_2$ drift under ATV and TAMP on Qwen2-VL-7B and Qwen3-VL-8B. Bold entries highlight the closest calibration source under each similarity metric and the lowest post-pruning drift in each target block, showing visually that the closest input source frequently fails to achieve the lowest activation drift (10 of 24 settings under kNN-5 and 14 of 24 under $\mathrm{MMD}^2$).

\begin{table}[htbp]
\centering
\small
\renewcommand{\arraystretch}{1.08}
\setlength{\tabcolsep}{0pt}
\begin{tabular*}{\textwidth}{@{\extracolsep{\fill}} l ccccc ccccc}
\toprule
& \multicolumn{5}{c}{Visual Tokens} & \multicolumn{5}{c}{Text Tokens} \\
\cmidrule(lr){2-6}\cmidrule(lr){7-11}
Calibration & Cos$\uparrow$ & $\mathrm{MMD}^2\downarrow$ & kNN-5$\uparrow$ & ATV $\ell_2\downarrow$ & TAMP $\ell_2\downarrow$ & Cos$\uparrow$ & $\mathrm{MMD}^2\downarrow$ & kNN-5$\uparrow$ & ATV $\ell_2\downarrow$ & TAMP $\ell_2\downarrow$ \\
\midrule
\multicolumn{11}{l}{\textit{Target benchmark: MMBench}} \\
MMBench & \textbf{0.977} & \textbf{0.036} & 0.810 & \textbf{0.226} & 0.238 & \textbf{0.983} & \textbf{0.101} & \textbf{0.932} & \textbf{0.274} & 0.298 \\
MMMU & 0.871 & 0.199 & 0.732 & 0.230 & 0.234 & 0.972 & 0.151 & 0.910 & 0.277 & \textbf{0.296} \\
OK-VQA & 0.956 & 0.086 & \textbf{0.842} & 0.230 & 0.233 & 0.931 & 0.344 & 0.901 & 0.282 & 0.303 \\
CC3M & 0.961 & 0.054 & 0.798 & 0.227 & \textbf{0.232} & 0.932 & 0.325 & 0.884 & 0.282 & 0.302 \\
\midrule
\multicolumn{11}{l}{\textit{Target benchmark: MMMU}} \\
MMBench & 0.850 & 0.187 & 0.758 & 0.275 & 0.289 & 0.972 & 0.123 & \textbf{0.921} & 0.296 & 0.322 \\
MMMU & \textbf{0.965} & \textbf{0.043} & \textbf{0.819} & \textbf{0.273} & \textbf{0.282} & \textbf{0.974} & \textbf{0.113} & 0.915 & \textbf{0.294} & \textbf{0.315} \\
OK-VQA & 0.778 & 0.368 & 0.714 & 0.291 & 0.292 & 0.899 & 0.434 & 0.880 & 0.314 & 0.329 \\
CC3M & 0.862 & 0.205 & 0.731 & 0.285 & 0.287 & 0.911 & 0.362 & 0.873 & 0.311 & 0.326 \\
\midrule
\multicolumn{11}{l}{\textit{Target benchmark: OK-VQA}} \\
MMBench & 0.932 & 0.132 & 0.811 & \textbf{0.233} & 0.244 & 0.939 & 0.342 & 0.900 & 0.296 & 0.324 \\
MMMU & 0.799 & 0.360 & 0.689 & 0.238 & 0.241 & \textbf{0.956} & \textbf{0.258} & 0.909 & 0.298 & \textbf{0.319} \\
OK-VQA & \textbf{0.999} & \textbf{0.002} & \textbf{0.919} & 0.234 & \textbf{0.237} & 0.953 & 0.277 & \textbf{0.927} & \textbf{0.290} & 0.320 \\
CC3M & 0.932 & 0.120 & 0.834 & \textbf{0.233} & 0.238 & 0.950 & 0.287 & 0.905 & 0.297 & 0.324 \\
\bottomrule
\end{tabular*}
\caption{Input-space proximity (centroid cosine, $\mathrm{MMD}^2$, and kNN-5) and post-pruning joint activation $\ell_2$ drift on Qwen2-VL-7B across four calibration sources and three target benchmarks (50\% sparsity, 128 calibration samples, 512 reference samples). Bold marks the closest input source or lowest activation drift within each target block.}
\label{tab:app-sim-qwen2vl}
\end{table}

\begin{table}[htbp]
\centering
\small
\renewcommand{\arraystretch}{1.08}
\setlength{\tabcolsep}{0pt}
\begin{tabular*}{\textwidth}{@{\extracolsep{\fill}} l ccccc ccccc}
\toprule
& \multicolumn{5}{c}{Visual Tokens} & \multicolumn{5}{c}{Text Tokens} \\
\cmidrule(lr){2-6}\cmidrule(lr){7-11}
Calibration & Cos$\uparrow$ & $\mathrm{MMD}^2\downarrow$ & kNN-5$\uparrow$ & ATV $\ell_2\downarrow$ & TAMP $\ell_2\downarrow$ & Cos$\uparrow$ & $\mathrm{MMD}^2\downarrow$ & kNN-5$\uparrow$ & ATV $\ell_2\downarrow$ & TAMP $\ell_2\downarrow$ \\
\midrule
\multicolumn{11}{l}{\textit{Target benchmark: MMBench}} \\
MMBench & 0.978 & 0.033 & 0.804 & \textbf{0.292} & 0.319 & \textbf{0.977} & \textbf{0.106} & \textbf{0.913} & \textbf{0.278} & \textbf{0.292} \\
MMMU & 0.930 & 0.130 & 0.776 & 0.300 & 0.303 & 0.966 & 0.148 & 0.888 & 0.280 & \textbf{0.292} \\
OK-VQA & 0.973 & 0.059 & \textbf{0.836} & 0.299 & 0.303 & 0.921 & 0.319 & 0.884 & 0.283 & 0.296 \\
CC3M & \textbf{0.988} & \textbf{0.021} & 0.813 & 0.294 & \textbf{0.301} & 0.910 & 0.340 & 0.856 & 0.286 & 0.300 \\
\midrule
\multicolumn{11}{l}{\textit{Target benchmark: MMMU}} \\
MMBench & 0.912 & 0.108 & 0.782 & \textbf{0.329} & 0.355 & 0.964 & 0.127 & \textbf{0.901} & 0.291 & 0.308 \\
MMMU & \textbf{0.955} & \textbf{0.048} & \textbf{0.834} & 0.330 & \textbf{0.338} & \textbf{0.969} & \textbf{0.109} & 0.895 & \textbf{0.288} & \textbf{0.304} \\
OK-VQA & 0.846 & 0.272 & 0.745 & 0.347 & 0.350 & 0.883 & 0.408 & 0.859 & 0.304 & 0.315 \\
CC3M & 0.866 & 0.207 & 0.740 & 0.338 & 0.344 & 0.884 & 0.378 & 0.845 & 0.302 & 0.315 \\
\midrule
\multicolumn{11}{l}{\textit{Target benchmark: OK-VQA}} \\
MMBench & 0.938 & 0.114 & 0.800 & 0.296 & 0.311 & 0.927 & 0.323 & 0.876 & 0.310 & 0.324 \\
MMMU & 0.913 & 0.213 & 0.758 & 0.303 & 0.297 & \textbf{0.945} & \textbf{0.253} & 0.885 & 0.309 & \textbf{0.322} \\
OK-VQA & \textbf{0.999} & \textbf{0.002} & \textbf{0.903} & 0.295 & \textbf{0.291} & 0.943 & 0.266 & \textbf{0.908} & \textbf{0.301} & \textbf{0.322} \\
CC3M & 0.973 & 0.046 & 0.847 & \textbf{0.292} & 0.295 & 0.932 & 0.301 & 0.877 & 0.305 & 0.330 \\
\bottomrule
\end{tabular*}
\caption{Input-space proximity (centroid cosine, $\mathrm{MMD}^2$, and kNN-5) and post-pruning joint activation $\ell_2$ drift on Qwen3-VL-8B across four calibration sources and three target benchmarks (50\% sparsity, 128 calibration samples, 512 reference samples). Bold marks the closest input source or lowest activation drift within each target block.}
\label{tab:app-sim-qwen3vl}
\end{table}

\FloatBarrier
\section{Additional Visualizations}
\label{app:visualizations}

\begin{figure}[htbp]
  \centering
  \begin{subfigure}[t]{0.24\textwidth}
    \centering
    \includegraphics[width=\linewidth]{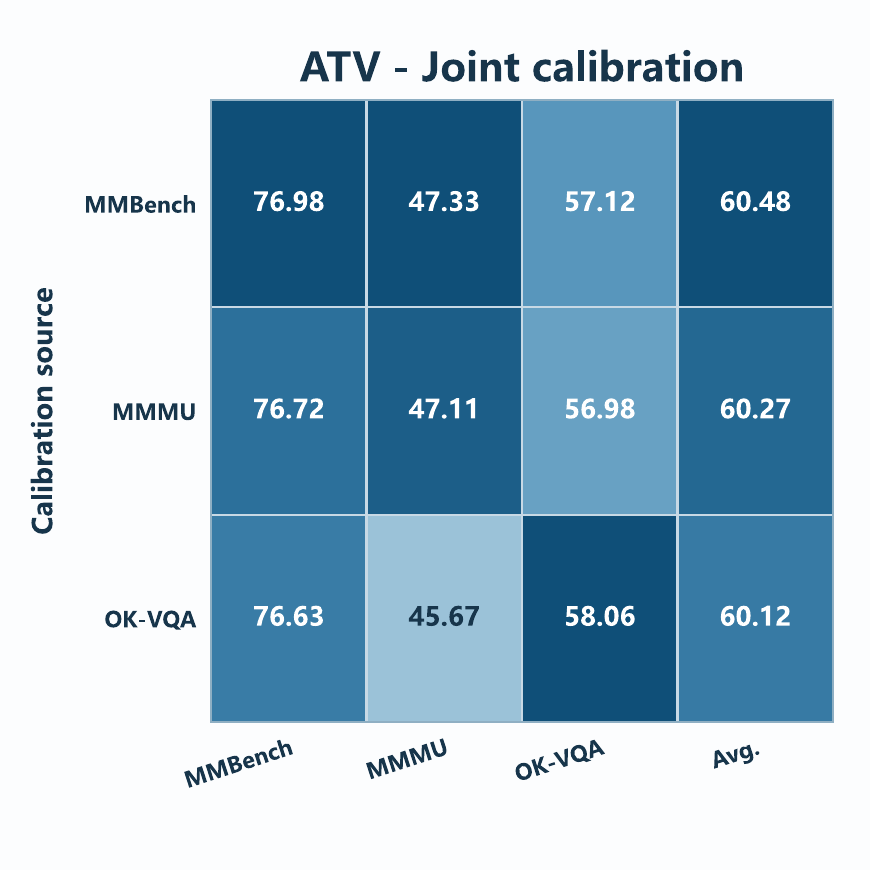}
    \caption{ATV (Joint)}
  \end{subfigure}\hfill
  \begin{subfigure}[t]{0.24\textwidth}
    \centering
    \includegraphics[width=\linewidth]{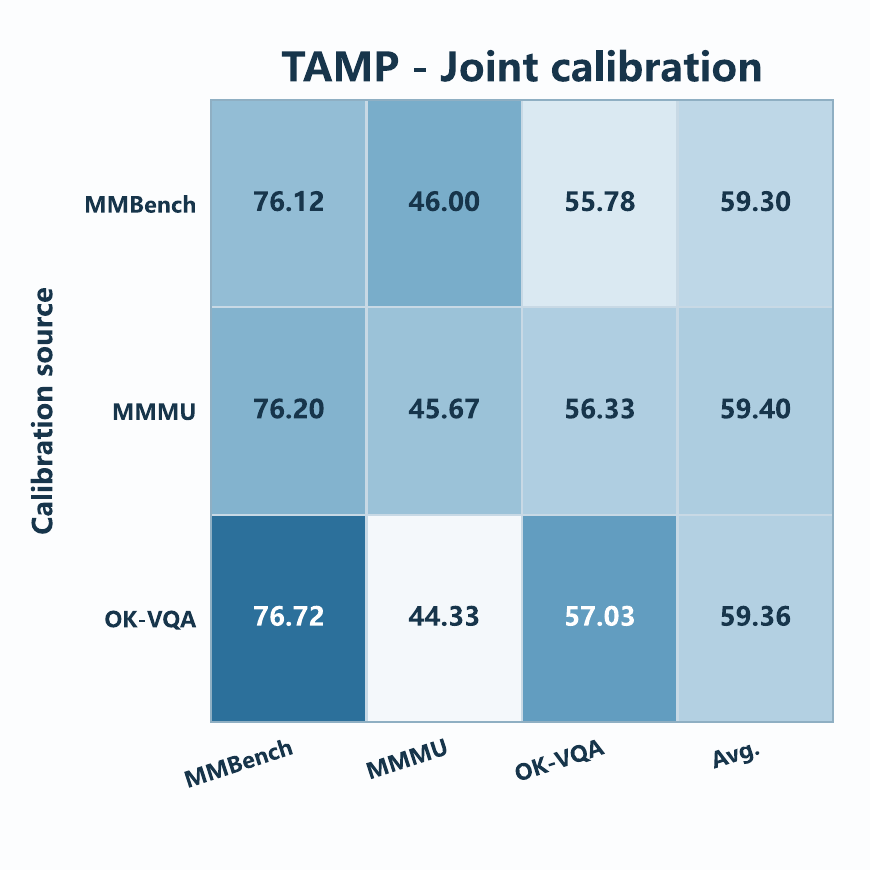}
    \caption{TAMP (Joint)}
  \end{subfigure}\hfill
  \begin{subfigure}[t]{0.24\textwidth}
    \centering
    \includegraphics[width=\linewidth]{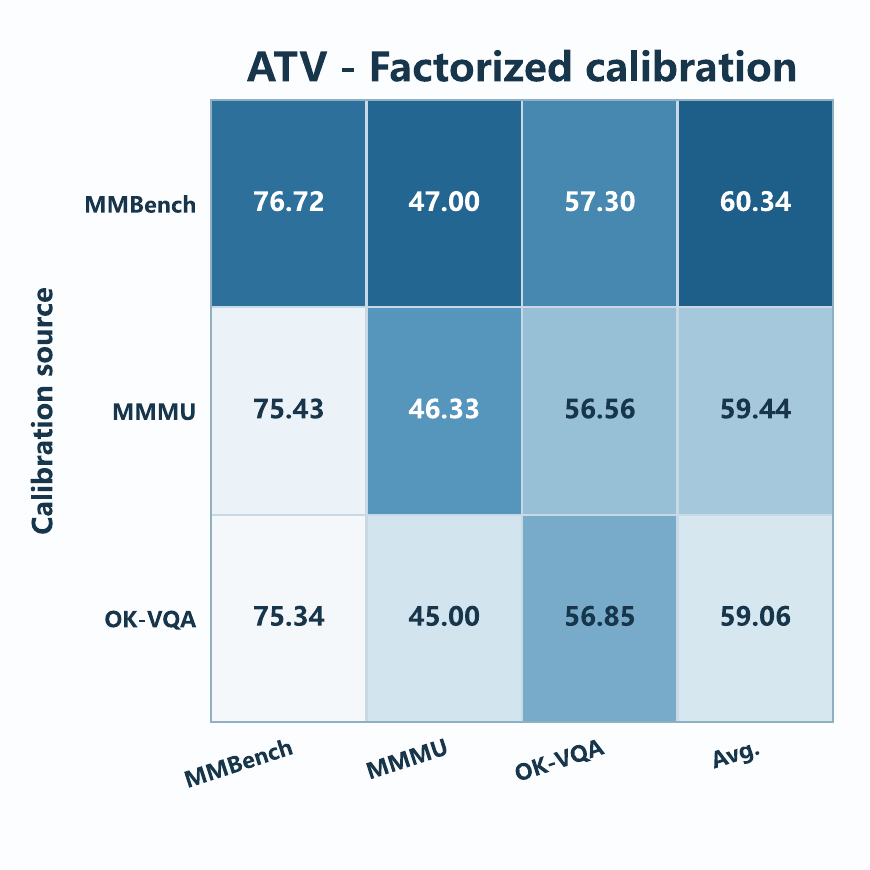}
    \caption{ATV (Fact.)}
  \end{subfigure}\hfill
  \begin{subfigure}[t]{0.24\textwidth}
    \centering
    \includegraphics[width=\linewidth]{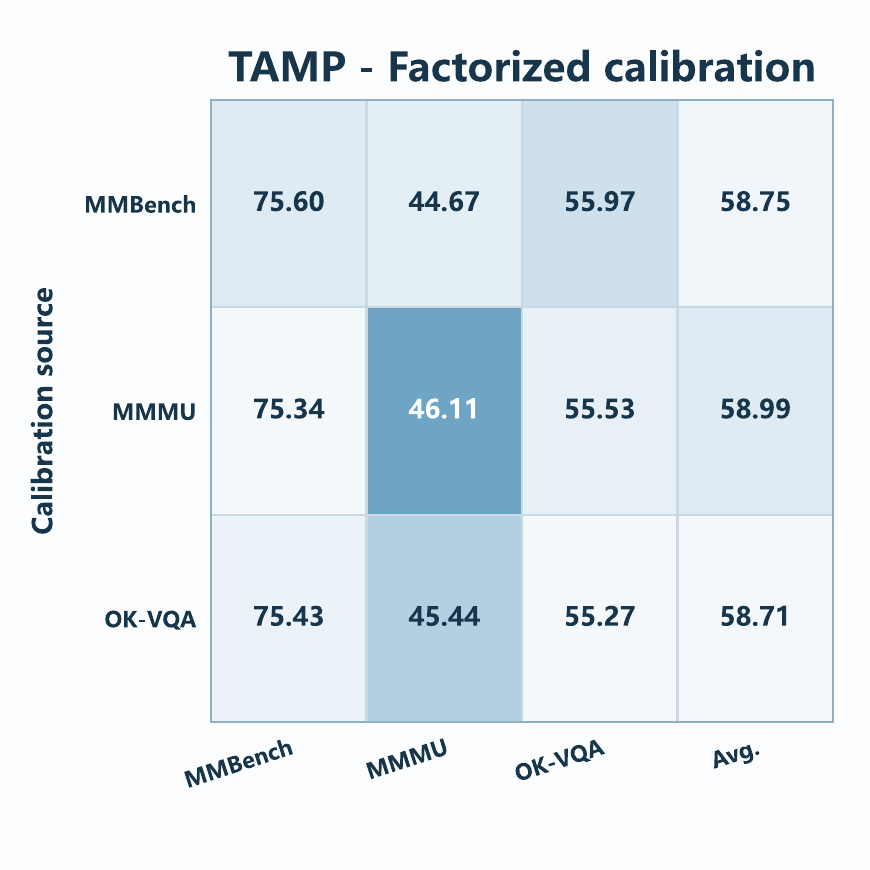}
    \caption{TAMP (Fact.)}
  \end{subfigure}
  \caption{Calibration-source heatmaps for ATV and TAMP on Qwen2-VL-7B across MMBench, MMMU, OK-VQA, and their average. Colors are normalized independently within each metric column across the four panels.}
  \label{fig:appendix-atv-tamp-calibration-heatmaps}
\end{figure}

\begin{figure}[htbp]
  \centering
  \begin{subfigure}[t]{0.24\textwidth}
    \centering
    \includegraphics[width=\linewidth]{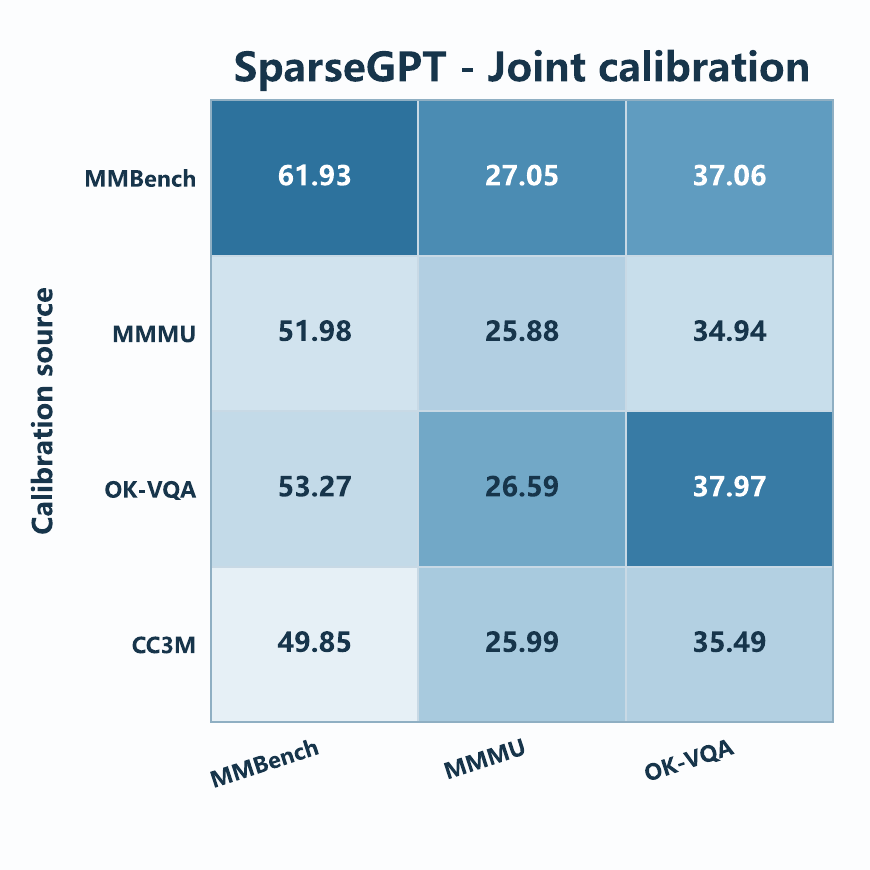}
    \caption{SparseGPT (Joint)}
  \end{subfigure}\hfill
  \begin{subfigure}[t]{0.24\textwidth}
    \centering
    \includegraphics[width=\linewidth]{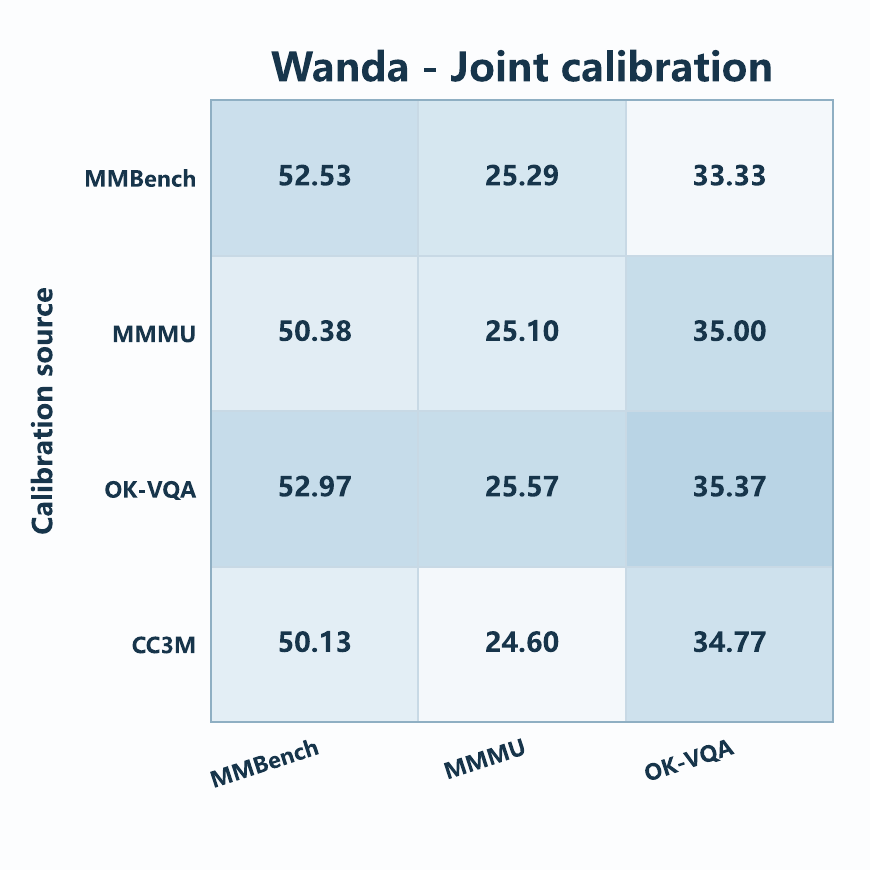}
    \caption{Wanda (Joint)}
  \end{subfigure}\hfill
  \begin{subfigure}[t]{0.24\textwidth}
    \centering
    \includegraphics[width=\linewidth]{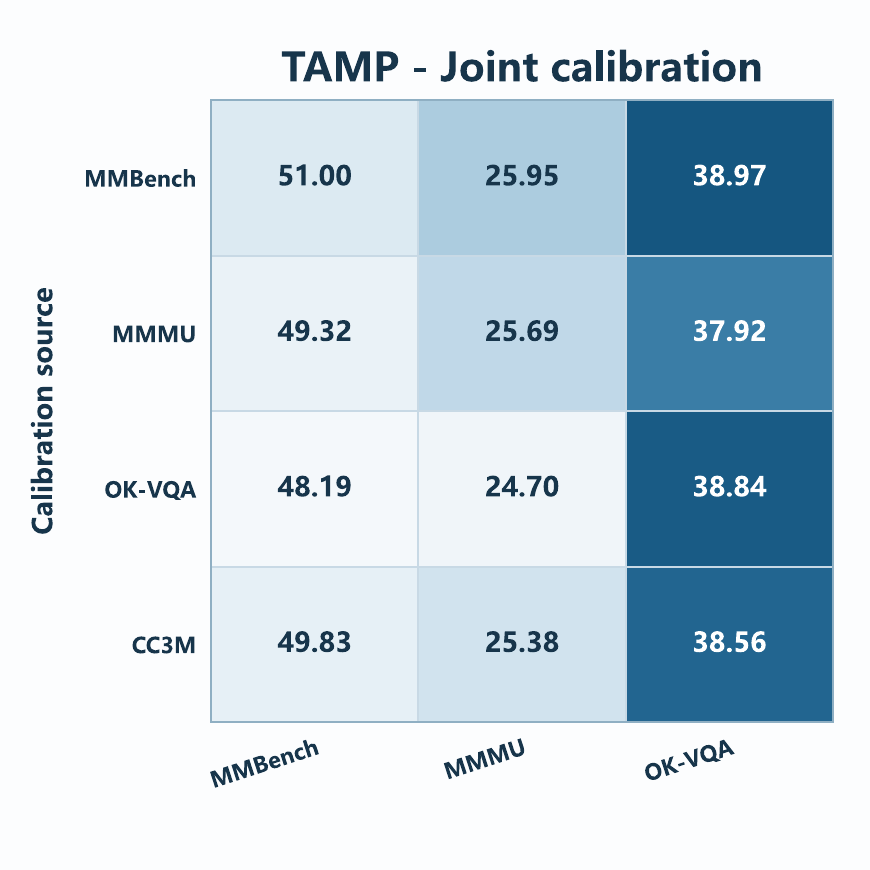}
    \caption{TAMP (Joint)}
  \end{subfigure}\hfill
  \begin{subfigure}[t]{0.24\textwidth}
    \centering
    \includegraphics[width=\linewidth]{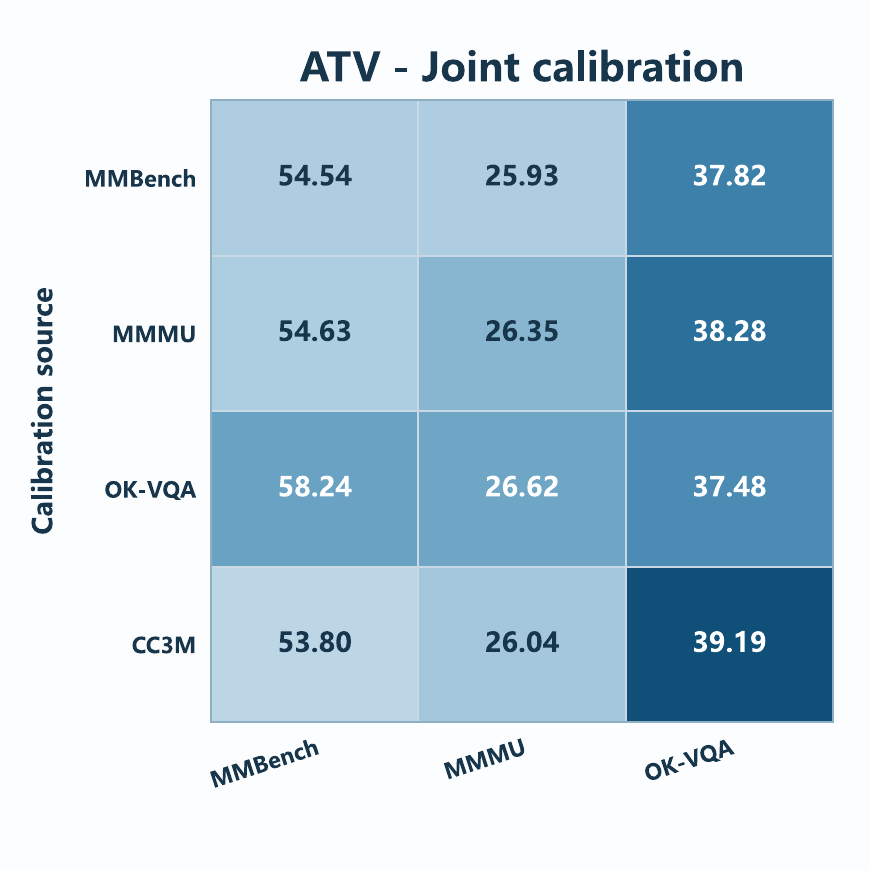}
    \caption{ATV (Joint)}
  \end{subfigure}

  \vspace{0.7em}

  \begin{subfigure}[t]{0.24\textwidth}
    \centering
    \includegraphics[width=\linewidth]{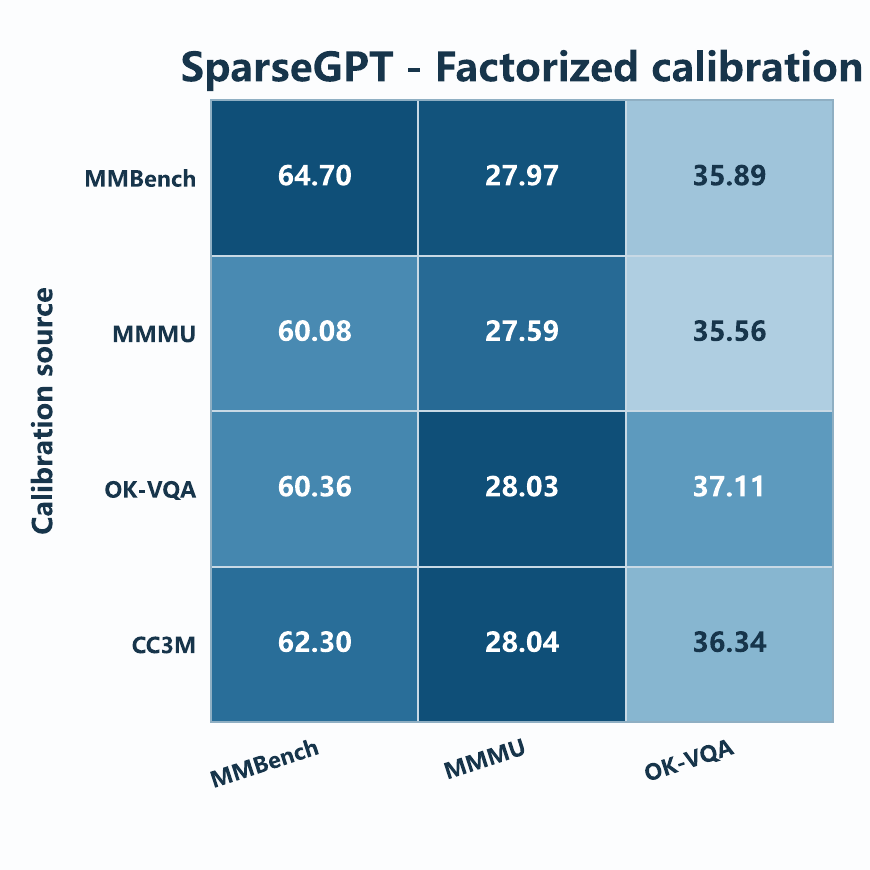}
    \caption{SparseGPT (Fact.)}
  \end{subfigure}\hfill
  \begin{subfigure}[t]{0.24\textwidth}
    \centering
    \includegraphics[width=\linewidth]{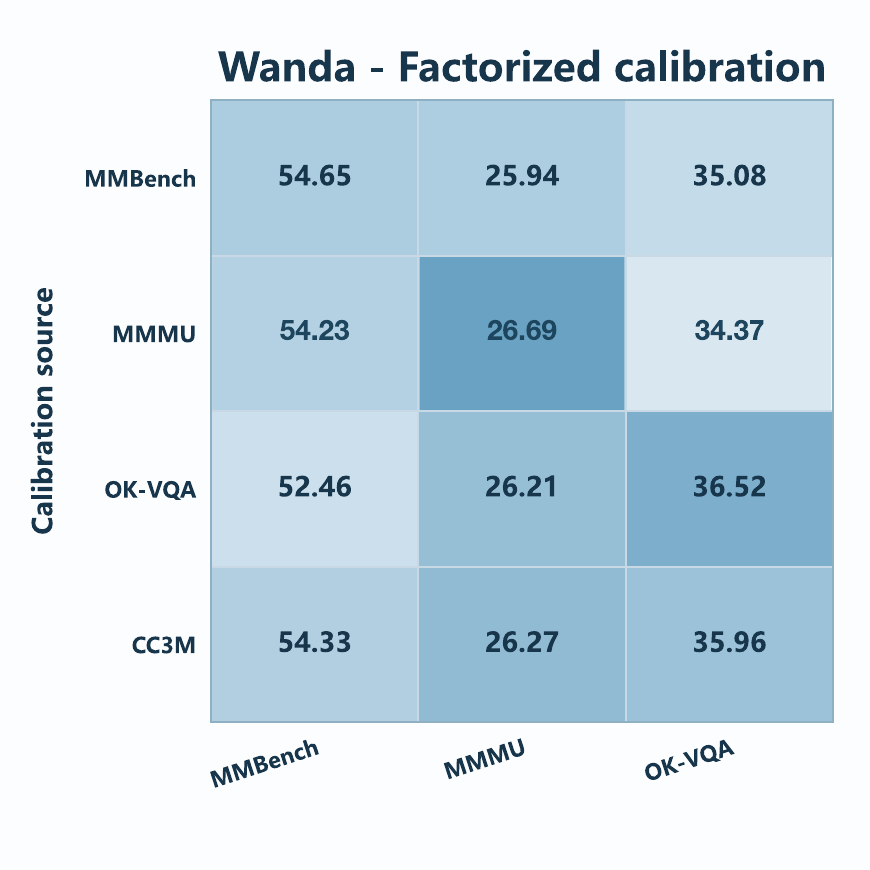}
    \caption{Wanda (Fact.)}
  \end{subfigure}\hfill
  \begin{subfigure}[t]{0.24\textwidth}
    \centering
    \includegraphics[width=\linewidth]{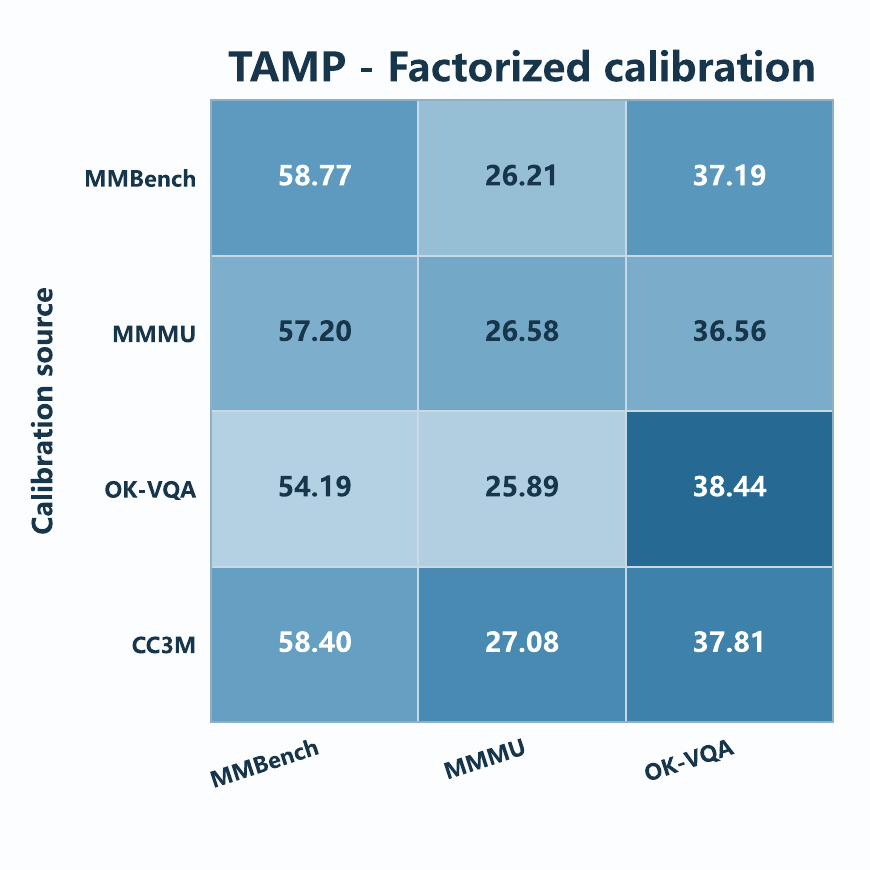}
    \caption{TAMP (Fact.)}
  \end{subfigure}\hfill
  \begin{subfigure}[t]{0.24\textwidth}
    \centering
    \includegraphics[width=\linewidth]{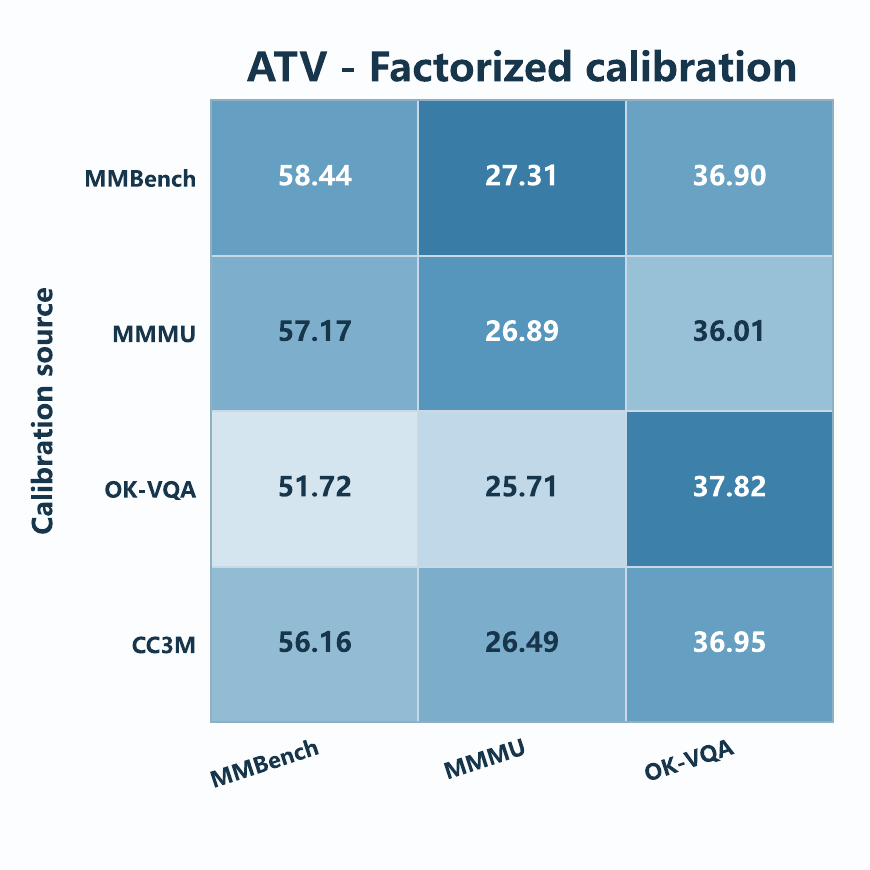}
    \caption{ATV (Fact.)}
  \end{subfigure}
  \caption{Calibration-source heatmaps for SparseGPT, Wanda, TAMP, and ATV on BLIP-2 FlanT5-XL across MMBench, MMMU, and OK-VQA. Colors are normalized independently within each evaluation column across all eight panels.}
  \label{fig:appendix-four-method-calibration-heatmaps}
\end{figure}

Figures~\ref{fig:appendix-atv-tamp-calibration-heatmaps} and \ref{fig:appendix-four-method-calibration-heatmaps} visualize calibration-source sensitivity across evaluation benchmarks on Qwen2-VL-7B and BLIP-2 FlanT5-XL. Each row represents a calibration source and each column an evaluation benchmark, with darker cells indicating higher accuracy within each column. High-performing cells frequently lie off the task-matched diagonal in both architectures, visually reinforcing that target-task identity alone does not reliably select the best calibration source.

\end{document}